\PassOptionsToPackage{dvipsnames}{xcolor}
\PassOptionsToPackage{pagebackref,breaklinks}{hyperref}
\documentclass[11pt,letterpaper]{lampstyle}
\usepackage[T1]{fontenc}

\usepackage[osf=false]{newpxtext}
\usepackage[varbb]{newpxmath}
\usepackage{pifont}   %
\colorlet{rsired}{tencentblue}
\colorlet{rsiredbg}{tencentblue!6}
\definecolor{rsislate}{HTML}{596675}    %
\definecolor{rsislatebg}{HTML}{E7ECF1}
\definecolor{rsiblue}{HTML}{0072B2}     %

\newcounter{finding}
\providecommand{\findingname}{Finding}
\newtcolorbox{finding}{enhanced, breakable=false, colback=rsiredbg, colframe=rsiredbg, boxrule=0pt,
  borderline west={2pt}{0pt}{rsired}, arc=0pt, outer arc=0pt, left=8pt, right=8pt, top=5pt, bottom=5pt,
  before skip=8pt, after skip=8pt, fontupper=\itshape,
  before upper={\stepcounter{finding}{\upshape\bfseries\color{rsired}\findingname~\thefinding.}~}}

\newtcolorbox{questions}[1][Research questions]{enhanced, colback=rsislatebg!55, colframe=rsislate!70,
  boxrule=0.4pt, arc=1.5mm, left=8pt, right=8pt, top=4pt, bottom=5pt, before skip=6pt, after skip=10pt,
  title={\sffamily\bfseries #1}, coltitle=white, colbacktitle=rsislate, toptitle=2pt, bottomtitle=2pt}

\colorlet{gaintint}{rsired!6}

\usepackage[shortlabels,inline]{enumitem}
\usepackage{xspace}
\usepackage{bbm}
\usepackage{dsfont}
\usepackage{marvosym}
\usepackage{environ}
\usepackage{fontawesome5}

\DeclareRobustCommand{\methodwordmark}{\texorpdfstring{{\normalfont\fontfamily{ppl}\fontseries{m}\fontshape{sc}\selectfont Lamp}}{LAMP}\xspace}
\DeclareRobustCommand{\ourmethod}{\methodwordmark}

\colorlet{lamptableheader}{tencentblue!12}
\colorlet{lamptableshade}{gray!10}
\hypersetup{
  pdfauthor={Yuheng Wang, Zhuohan Bao, Runde Yang, Qiran Zhang, Fengyuan Ran, Ruijie Shi, Qi He, Haijie Gu, Lei Xiao, Shijia E, Chen Qian},
  pdftitle={LAMP: Learning Agentic Multidimensional Planning for Image Editing},
  pdfsubject={Image editing and multidimensional planning}
}
\newcommand{\lampprojectlinks}{%
  {\small
  \href{https://huggingface.co/yanghuabei/LAMP-Tencent}{%
    \raisebox{-0.3ex}{\includegraphics[height=1.9ex]{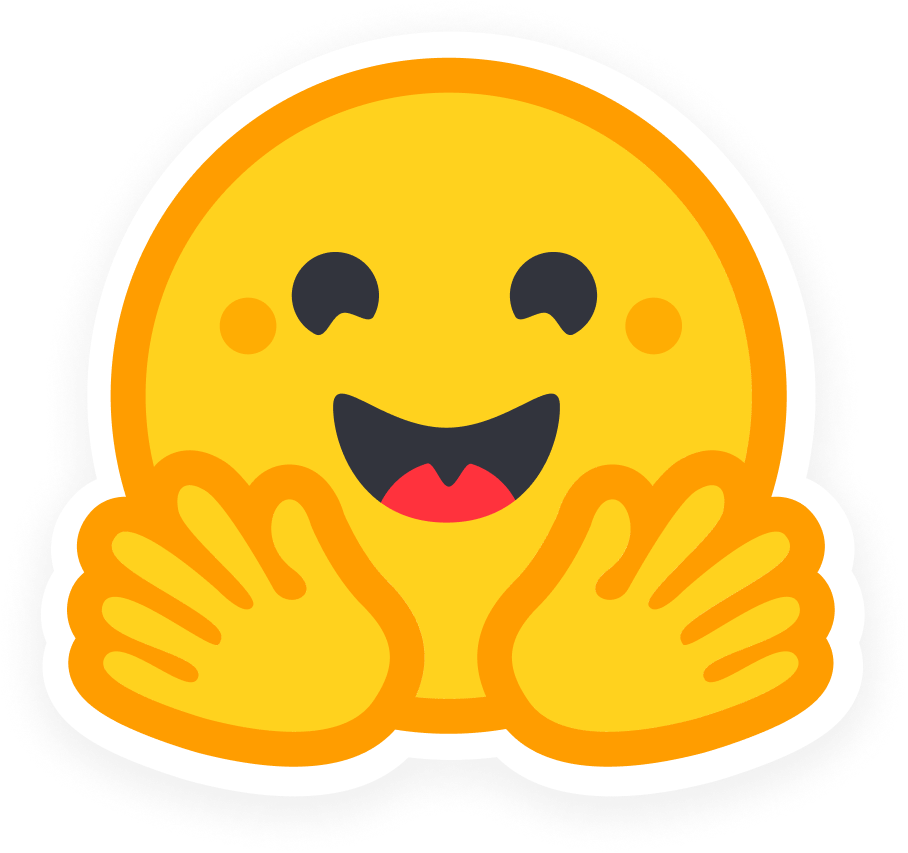}}\enspace Hugging Face}%
  \qquad
  \href{https://github.com/Yanghuabei-design/LAMP-Tencent}{%
    \textcolor{black}{\faGithub}\enspace GitHub}}%
}
\patchcmd{\mymaketitle}
  {\contributionlist\par}
  {\contributionlist\par\vskip 2mm\lampprojectlinks\par}
  {}{\PackageError{lamp}{Could not insert project links}{Check the title layout.}}
\RenewEnviron{abstract}{\global\let\lampsummary\BODY}
\let\lampfigure\figure
\let\lampendfigure\endfigure
\renewenvironment{figure}[1][tbp]{\lampfigure[#1]\centering\captionsetup{margin=0pt,width=\linewidth}}{\lampendfigure}
\title{LAMP: Learning Agentic Multidimensional Planning for Image Editing}
\renewcommand{\authorfont}{\fontsize{11.5}{14}\selectfont}
\author{Yuheng Wang\textsuperscript{$\spadesuit\diamondsuit\dagger$} \quad Zhuohan Bao\textsuperscript{$\spadesuit$} \quad Runde Yang\textsuperscript{$\spadesuit$} \quad Qiran Zhang\textsuperscript{$\spadesuit$} \quad Fengyuan Ran\textsuperscript{$\heartsuit$}\\[0.25em]
Ruijie Shi\textsuperscript{$\clubsuit$} \quad Qi He\textsuperscript{$\diamondsuit$} \quad Haijie Gu\textsuperscript{$\diamondsuit$} \quad Lei Xiao\textsuperscript{$\diamondsuit$} \quad Shijia E\textsuperscript{$\diamondsuit$\,\Letter} \quad Chen Qian\textsuperscript{$\spadesuit$\,\Letter}}
\renewcommand{\affiliationlist}{%
  \affiliationformat[\spadesuit]{Shanghai Jiao Tong University}\qquad
  \affiliationformat[\heartsuit]{Peking University}\\[0.2em]
  \affiliationformat[\clubsuit]{Massachusetts Institute of Technology}\qquad
  \affiliationformat[\diamondsuit]{Tencent}%
}
\contribution{$\dagger$ Project leader. \Letter\ Corresponding authors.}
\checkdata[Keywords]{Black-box image editing; multidimensional planning; action-effect prediction}

\begin{document}
\raggedbottom

\begin{abstract}
Iterative image editing must correct defects without damaging satisfactory content. Advertising images make this challenging: readability and visual appeal must coexist with product fidelity and brand consistency. Diagnosing a defect does not identify the edit with the fewest side effects. We introduce LAMP, Learning Agentic Multidimensional Planning, for selective refinement with fixed black-box image models. LAMP converts evaluator feedback into structured problems and candidate actions. A lightweight action-conditioned predictor estimates cross-dimensional quality changes before execution, enabling comparison of gains and preservation risks. Observed outcomes determine image retention, with rollback for protected-score violations and memory guiding revisions. This separates which edit to attempt from which image to retain, without modifying the image model. In a separate offline study of 120 edits from fifteen held-out tasks, the predictor reaches mean per-dimension Spearman $0.271$, with only a small MAE advantage over zero-change prediction. Online results show less mean degradation than tested iterative baselines on available advertising cohorts and task-dependent accuracy--preservation trade-offs, without isolating prediction from retention. These findings motivate predictive planning as a complement to reactive feedback.
\end{abstract}

\def\abstractlist{{\abstractinfont\lampsummary}}
\maketitle

\begin{figure*}[t]
\centering
\includegraphics[width=0.9\linewidth]{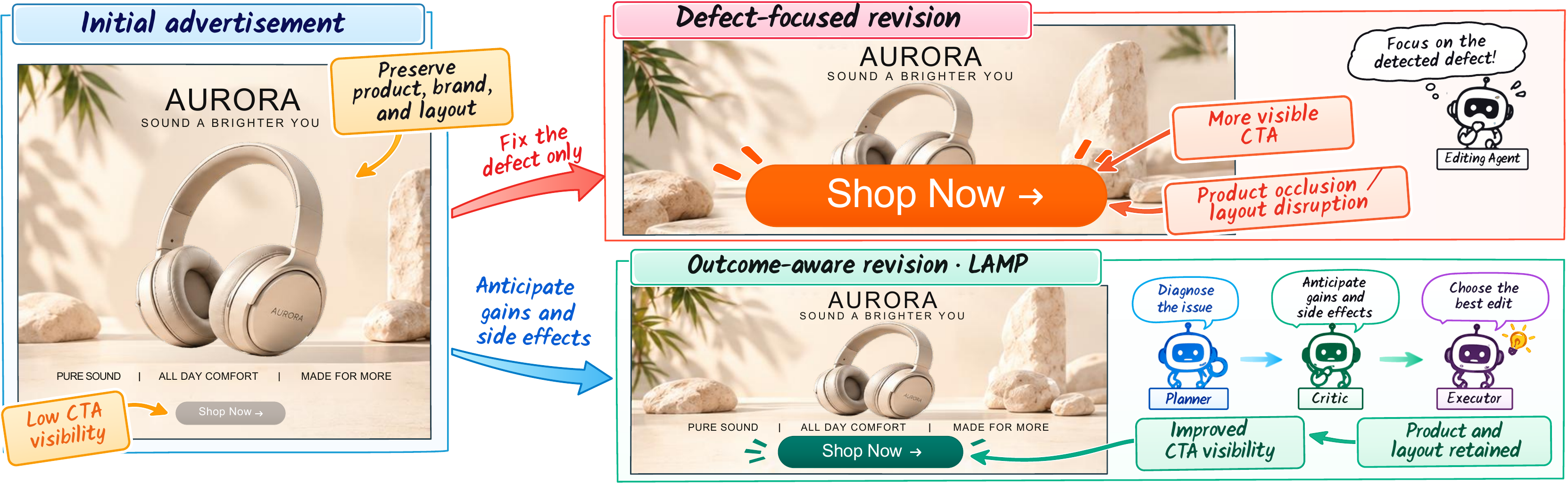}
\caption{\textbf{Illustration of the tension between defect correction and content preservation in advertising image editing.} An edit that improves a target attribute can damage content that already meets the requirements. Different actions may address the same defect while producing different effects on the rest of the image. Diagnosing the current image alone does not reveal these benefits and side effects.}
\label{fig:teaser}
\end{figure*}


\section{Introduction}
\label{sec:intro}

Advertising image editing must improve a creative while preserving product identity, brand elements, legible text, and message clarity~\cite{cap2025,ecomiq2026,posterreward2026}. Instruction-guided editing enables targeted revision~\cite{brooks2023instructpix2pix}, but successful modification does not imply preservation~\cite{kim2025augclip}. Benchmarks examine control over objects, attributes, and text~\cite{wang2023editbench}. Diffusion editing balances input fidelity against realism~\cite{meng2021sdedit}, while attention-based control seeks to maintain source layout~\cite{hertz2022prompttoprompt}. For a satisfactory creative, the goal is selective refinement: address defects while avoiding unintended damage to content that already meets the requirements.

Feedback-driven agents extend image editors through repeated diagnosis and revision~\cite{wu2024sld,photoagent2026,lin2026jarvisevo}. Yet instruction fulfillment and content preservation remain distinct~\cite{kim2025augclip,giebench2025}: making a CTA\footnote{CTA (call to action) is a message or visual cue prompting a response.} more prominent can improve readability while crowding the product or weakening visual balance, as illustrated in Figure~\ref{fig:teaser}. Subsequent corrections may undo earlier gains and accumulate semantic drift~\cite{shen2026imagagent}. Because each retained image conditions later interventions, preservation matters throughout the trajectory. Stronger tools and repeated feedback do not by themselves determine whether another correction is worth executing.

The gap is between \emph{diagnosing a defect} and \emph{predicting an intervention's consequences}. Evaluators describe problems and assess completed outputs~\cite{ku2023viescore,lmm4edit2025,editscore2026}; a low score does not identify the edit with the fewest side effects. Enlarging text, increasing contrast, or moving a text block can address the same defect but affect different image regions~\cite{pan2025icebench,sun2025iebench}. An aggregate score can conceal reduced product fidelity behind improved aesthetics. Editing and inpainting benchmarks~\cite{basu2023editval,wang2023editbench}, image--text compatibility metrics for captioning~\cite{hessel2021clipscore}, and human-preference models~\cite{xu2023imagereward,kirstain2023pickapic} assess realized outcomes without comparing unexecuted actions on the image. Selecting the next edit requires anticipating gains and unintended damage across requirements, beyond defect severity.

At a black-box interface, the controller cannot directly enforce internal attention or source-feature preservation~\cite{hertz2022prompttoprompt,tumanyan2023plugandplay}. Executing every candidate reveals its effects but incurs additional image-model calls. Drawing on model-based action prediction~\cite{deisenroth2011pilco,chua2018pets}, we instead estimate one-step cross-dimensional score changes before execution, without simulating future images or optimizing a multi-step policy. Prediction errors and imperfect evaluation proxies remain important~\cite{janner2019mbpo,pan2022misspecification,gao2022overoptimization}. We therefore separate predictive selection from post-edit verification: predictions guide which edit to attempt, and observed changes determine image retention.

We introduce \methodwordmark{}, a framework for outcome-aware image refinement with fixed black-box models. LAMP translates evaluator feedback into structured diagnoses and candidate interventions. Conditioned on the image, scores, and proposed action, a lightweight predictor jointly estimates cross-dimensional quality changes and hard-constraint satisfaction to inform candidate screening and weighted ranking. Post-edit evaluation determines image retention, reverting outputs that violate protected-score thresholds. Memory carries preservation requirements and unsuccessful attempts across rounds. This design decouples \emph{action selection} from \emph{image retention}: predicted effects guide which edit to attempt, while observed outcomes determine which result to retain.

The predictor learns from offline editing records without updating the generator or editor. Experiments on advertising and public editing tasks examine action-effect prediction, revision outcomes, and evaluator reliability, assessing final quality, change from the initial image, and dimension-wise preservation as complementary measures. The separate offline predictor study finds positive rank correlation but only a small MAE advantage over zero-change prediction. Available online advertising cohorts show less mean degradation than the tested iterative baselines, while public benchmarks expose task-dependent completion, accuracy, and preservation trade-offs. These comparisons do not isolate prediction from retention or establish unseen-task generalization. Together, they motivate prospective action comparison and observed verification as complementary decisions, with each requiring its own validation.

Our contributions are threefold:
\begin{itemize}
    \item \textbf{Action-effect formulation.} We formulate black-box refinement as candidate selection by predicted cross-dimensional changes, exposing gains and unintended damage beyond severity.
    \item \textbf{Outcome-aware planning.} \ourmethod{} integrates learned action-effect prediction, memory-based screening, and post-edit regression checks to separate action selection from image retention around fixed black-box models.
    \item \textbf{Empirical characterization.} Advertising and public editing experiments examine action prediction, revision outcomes, and evaluator reliability.
\end{itemize}

\section{Related Work}
\label{sec:related}

\begin{figure*}[t]
\centering
\includegraphics[width=1\linewidth]{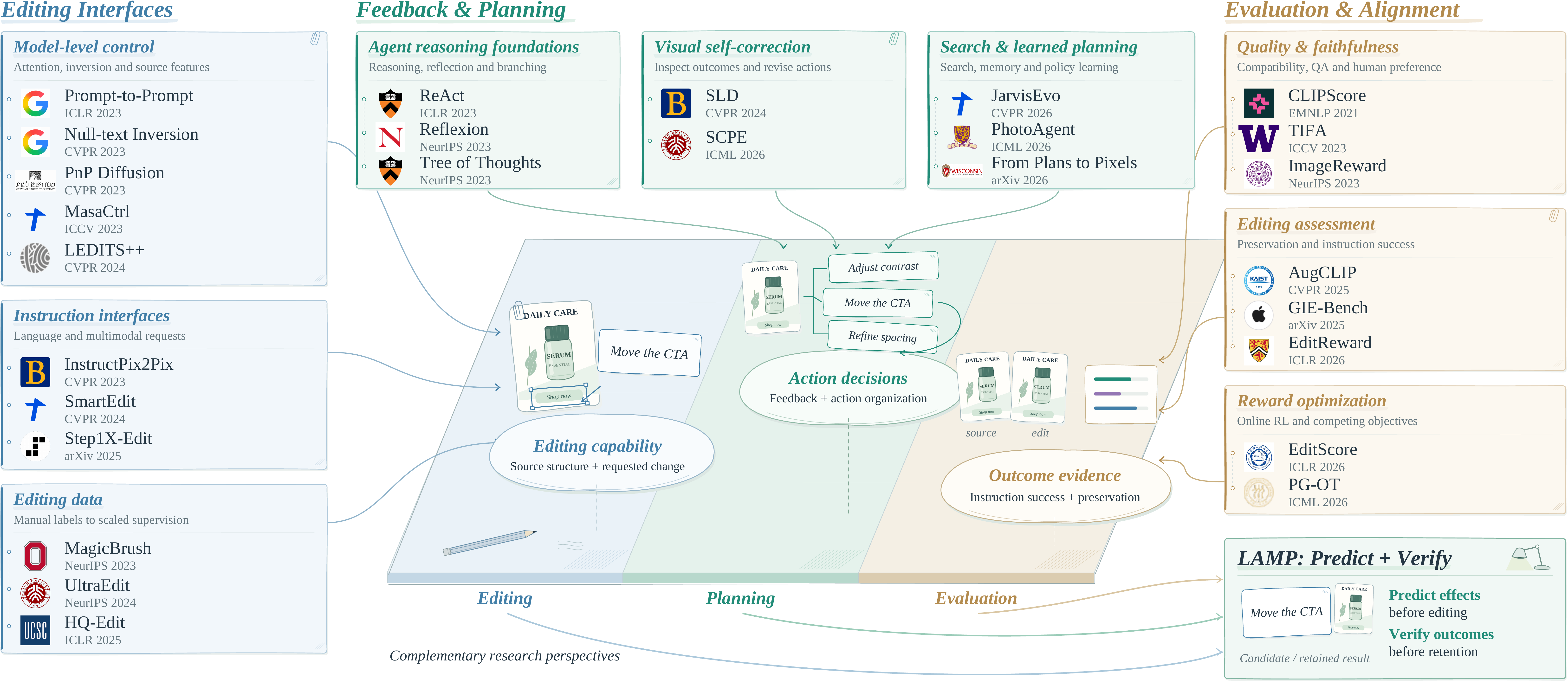}
\caption[Complementary perspectives on image refinement.]{\textbf{Complementary perspectives on image refinement.} Editing interfaces cover model-level control~\cite{hertz2022prompttoprompt,mokady2022nulltext,tumanyan2023plugandplay,cao2023masactrl,brack2024ledits}, instruction following~\cite{brooks2023instructpix2pix,huang2024smartedit,step1xedit}, and editing data~\cite{zhang2023magicbrush,ultraedit,hqedit}. Feedback and planning encompass agent reasoning foundations~\cite{yao2022react,shinn2023reflexion,yao2023tot}, visual self-correction~\cite{wu2024sld,scpe2026}, and search or learned planning~\cite{lin2026jarvisevo,photoagent2026,plans2pixels2026}. Evaluation and alignment include quality and faithfulness~\cite{hessel2021clipscore,hu2023tifa,xu2023imagereward}, editing assessment~\cite{kim2025augclip,giebench2025,wu2025editreward}, and reward optimization~\cite{editscore2026,pgot2026}. Arrows indicate technical connections rather than a strict chronological or replacement hierarchy. \ourmethod{} connects these perspectives by predicting candidate effects before execution and verifying realized outcomes before image retention.}
\label{fig:related-map}
\end{figure*}

Image refinement brings together three lines of research: controlling what an editor changes, organizing edits through feedback and planning, and evaluating whether an outcome meets the intended requirements. These lines have developed in parallel rather than as successive replacements. As illustrated in Figure~\ref{fig:related-map}, we organize the literature around their interfaces and decision signals: what can be controlled, how the next intervention is chosen, and what evidence supports retaining its result.

\subsection{From Internal Editing Controls to Instruction Interfaces}

\paragraph{Preserving structure through model-level control.}
Diffusion editing provides several ways to condition a change on a source image. Prompt-to-Prompt controls cross-attention~\cite{hertz2022prompttoprompt}, while MasaCtrl uses mutual self-attention for consistent synthesis and editing~\cite{cao2023masactrl}. Real-image editing also motivates inversion, as in Null-text Inversion~\cite{mokady2022nulltext} and LEdits++~\cite{brack2024ledits}. Plug-and-Play Diffusion Features injects source-image features into generation and manipulates spatial features and self-attention to retain semantic layout without retraining the model~\cite{tumanyan2023plugandplay}. These mechanisms address how a requested change can coexist with source structure. Attention and feature manipulation nevertheless require access to internal computations: fixed weights do not imply a black-box interface.

\paragraph{Learning an instruction-following interface.}
Instruction-guided editing exposes a different interface: a source image and a natural-language request. InstructPix2Pix trains a conditional diffusion model on generated editing examples and performs inference without per-image fine-tuning or inversion~\cite{brooks2023instructpix2pix}. SmartEdit incorporates multimodal language understanding to handle complex instructions~\cite{huang2024smartedit}, alongside broader instruction-driven frameworks such as Step1X-Edit~\cite{step1xedit}. The accompanying data ecosystem includes manually annotated examples in MagicBrush~\cite{zhang2023magicbrush}, high-quality instruction-edit pairs in HQ-Edit~\cite{hqedit}, and fine-grained editing at scale in UltraEdit~\cite{ultraedit}. Improving instruction understanding and supervision expands the interventions an editor can carry out, but does not by itself specify which intervention to attempt at a particular refinement state.

\paragraph{The remaining decision at a black-box interface.}
Internal controls and instruction interfaces are complementary; neither is a universal replacement for the other. With a black-box API, an external controller cannot directly enforce attention maps or source-feature injection. It can instead condition instructions on observed images and feedback, choose among available actions, and inspect returned results. The question is not how to build a stronger editor, but how to use a fixed editor selectively when candidate actions address the same defect with different side effects.

\subsection{From Feedback-Driven Revision to Learned Planning}

\paragraph{Closing the loop around generated outcomes.}
General agent frameworks provide mechanisms for reasoning and acting, using verbal reflection, or exploring alternative paths~\cite{yao2022react,shinn2023reflexion,yao2023tot}. In visual generation, SLD evaluates image--prompt alignment and uses an LLM controller to correct inaccuracies through an iterative loop~\cite{wu2024sld}. SCPE applies self-correction to human--object interaction editing by refining prompts for image-to-video generation and extracting an edited frame~\cite{scpe2026}. These examples show how feedback can turn a single instruction into repeated intervention, but their tasks, tools, and correction mechanisms differ. Evidence of self-correction in one setting should not be interpreted as a general guarantee of preservation in another.

\paragraph{Planning beyond a single correction.}
Planning methods address the decomposition and ordering of edits, not only the wording of the next instruction. PhotoAgent combines tree-search planning with memory and visual feedback for autonomous aesthetic editing~\cite{photoagent2026}. From Plans to Pixels learns a planner that decomposes a task and an orchestrator that selects tools and regions; outcome rewards train execution, and successful trajectories further improve planning~\cite{plans2pixels2026}. JarvisEvo combines iterative editing, tool selection, evaluation, and reflection with synergistic editor--evaluator policy optimization~\cite{lin2026jarvisevo}. IMAGAgent decomposes instructions through constraint-aware planning, orchestrates heterogeneous visual tools using historical context, and applies multi-expert reflection to completed edits~\cite{shen2026imagagent}. Its plan--execute--reflect loop already combines planning, memory, and outcome feedback; these mechanisms alone do not distinguish \ourmethod{}. Our focus is an explicit, offline-learned estimate of candidate-wise score changes before execution, followed by observed-score retention checks around a fixed image model. These approaches already use editing outcomes. They differ in learned decisions, outcome signals, and optimized components, not simply in whether they plan.

\paragraph{Predicting an intervention rather than only diagnosing a defect.}
A diagnosis identifies what is unsatisfactory; it need not determine which correction has the most favorable consequences. A search procedure can compare realized alternatives, while a learned policy can map feedback to an action. \ourmethod{} takes a complementary approach: an offline-trained predictor estimates a candidate's multidimensional score changes and hard-pass probabilities before execution, supporting screening and ranking around fixed image models. It does not learn a multi-step editing policy or establish optimal planning. Its central separation is between choosing an edit using predicted effects and retaining an image using observed outcomes.

\subsection{From Output Evaluation to Outcome-Aware Decisions}

\paragraph{Making the evaluation target explicit.}
Visual evaluation covers different objectives rather than a single notion of quality. CLIPScore measures image--text compatibility~\cite{hessel2021clipscore}; ImageReward models human preferences~\cite{xu2023imagereward}; TIFA uses question answering to assess text-to-image faithfulness~\cite{hu2023tifa}. Editing-specific reward models such as EditReward assess instruction-guided edits~\cite{wu2025editreward}. Preservation introduces a further distinction. AugCLIP evaluates the balance between source preservation and the changes required by a target instruction~\cite{kim2025augclip}, while GIE-Bench separately examines functional correctness and non-target content preservation~\cite{giebench2025}. These objectives matter for selective refinement: fulfilling a requested change does not imply that unrelated content remains satisfactory.

\paragraph{Using scores for optimization does not remove objective conflicts.}
Reward models can guide editing policies, as demonstrated by EditScore's use in online reinforcement learning~\cite{editscore2026}. However, optimization can exploit errors in a proxy rather than improve the intended objective~\cite{pan2022misspecification,gao2022overoptimization,skalse2022rewardhacking}. Multi-objective decision-making distinguishes competing criteria~\cite{roijers2013multiobjective}; PG-OT studies Pareto-guided multi-reward alignment and evaluates joint improvement and deterioration~\cite{pgot2026}. This motivates examining a vector of outcomes, not treating an aggregate increase as evidence that every requirement improved. \ourmethod{} retains separate quality dimensions and hard requirements, but its ranking weights and preservation thresholds still specify trade-offs rather than eliminate them.

\paragraph{Learning consequences from editing records.}
Model-based reinforcement learning offers a related principle: learning an outcome model to inform decisions instead of relying exclusively on direct trials~\cite{deisenroth2011pilco,chua2018pets,janner2019mbpo}. \ourmethod{} applies this principle to one-step score changes conditioned on an image and candidate action, rather than simulating future images or optimizing a policy through model rollouts. An output evaluator can score a completed edit; the action-effect predictor estimates how its evaluation may change before that edit exists. This is a predictive decision aid, not an independently verified outcome or a guarantee of content preservation.

\paragraph{Verification remains a separate requirement.}
Offline models can be unreliable beyond the data supporting their predictions. MOPO addresses distribution shift in offline policy optimization using dynamics-uncertainty penalties~\cite{yu2020mopo}; its return bounds do not transfer to \ourmethod{}. Our auxiliary output is a residual indicator, not calibrated confidence, and training on accepted edits limits coverage of unsuccessful interventions. Post-edit evaluation is therefore needed to assess realized changes even after predictive screening. Taken together, the literature motivates separating editing capability, prospective action comparison, and outcome verification. \ourmethod{} connects these functions without claiming that an editor, evaluator, or predictor alone resolves all their limitations.


\section{Method}
\label{sec:method}


\subsection{Task Formulation}
\label{sec:formulation}

Given a seed image \(x_0\) and a creative specification \(c\) comprising the prompt, product and brand requirements, and references, we seek quality improvements within an interaction budget \(B\). The generator \(G\) and editor \(E_{\text{edit}}\) remain fixed black boxes. At step \(t\), an external evaluator returns \((s_t,h_t,r_t)=E(x_t;c)\), where \(s_t\in\mathbb{R}^{d}\) contains quality scores, \(h_t\in\{0,1\}^{|H|}\) indicates satisfaction of hard requirements \(H\), and \(r_t\) describes defects. Refinement balances quality gains against unintended damage. Continuous objectives permit trade-offs~\cite{miettinen1998multiobjective,ehrgott2005multicriteria}, whereas hard requirements cannot be compensated by other score gains~\cite{deb2000constraints}. Predictive screening and post-edit thresholds approximate this objective without guaranteeing constraint satisfaction.

Conditioned on this feedback and memory \(M_t\) of prior edits and protected dimensions, policy \(\pi\) selects action \(a_t\). Execution via \(G\) or \(E_{\text{edit}}\), denoted by \(\mathcal{T}\), yields a candidate \(\widetilde{x}_{t+1}\); post-edit evaluation determines image retention:
\begin{equation}
\label{eq:objective}
\begin{aligned}
a_t &= \pi(x_t,s_t,h_t,r_t,M_t), \\
\widetilde{x}_{t+1} &= \mathcal{T}(x_t,a_t), \\
x_{t+1} &=
\begin{cases}
\widetilde{x}_{t+1}, & \text{if accepted after evaluation}, \\
x_t, & \text{otherwise}.
\end{cases}
\end{aligned}
\end{equation}
The interaction budget satisfies \(\sum_{t=0}^{T-1}\mathrm{cost}(a_t)\le B\)~\cite{altman1999cmdp}. We control interaction with a round budget that counts accepted and rejected attempts alike, without enforcing equal cumulative resource use. Memory incorporates each outcome independently of image retention.

\subsection{LAMP}
\label{sec:method:lamp}

\begin{figure*}[t]
\centering
\includegraphics[width=\linewidth]{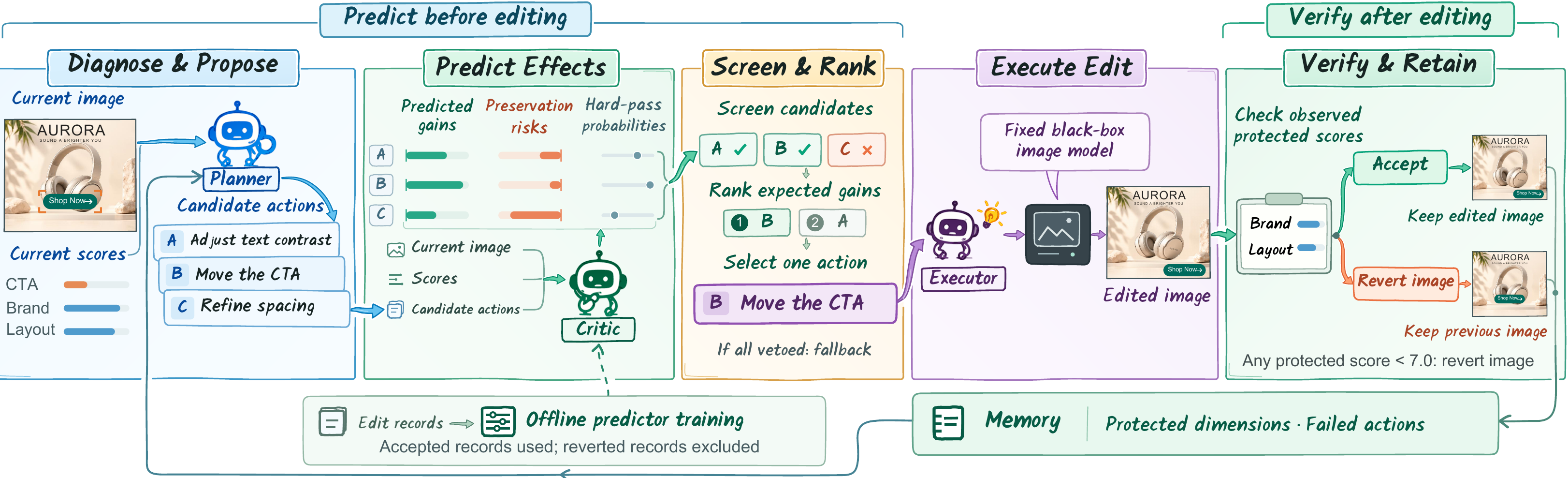}
\caption{\textbf{Overview of LAMP.} Predicted multidimensional effects rank candidates before black-box execution; protected-score violations trigger rollback. Memory carries accepted and rejected attempts forward.}
\label{fig:framework}
\end{figure*}

To balance editing gains and preservation risks, \ourmethod{} maps the current image, evaluator feedback, and editing history to the next retained image. As illustrated in Figure~\ref{fig:framework}, the framework treats action selection and image retention as distinct decisions within a closed-loop refinement process. We next detail structured diagnosis and candidate generation, cross-dimensional effect prediction, and constraint-aware selection with outcome verification.

\paragraph{Structured diagnosis and candidate generation.}
\label{sec:method:diagnose}
Scores identify unmet requirements but leave the location and form of intervention unspecified. Building on feedback-guided revision~\cite{lin2026jarvisevo,scpe2026}, \ourmethod{} uses \(x_t\) and \(M_t\) to organize \((s_t,h_t,r_t)\) into a problem list \(P_t\), linking affected dimensions and severity to optional regions and possible causes. High-priority entries connect diagnosis to candidate construction, while memory filters unsuccessful actions.

A defect admits different corrections with distinct side effects. We therefore construct a candidate set \(\mathcal{A}_t\), each action specifying an instruction, type, and optional region. Unlike masked blending~\cite{avrahami2022blended} or point-based manipulation~\cite{mou2024dragondiffusion,shi2024dragdiffusion}, region hints express intent without enforcing spatial preservation. Revision stops when no actionable problems or candidates remain; otherwise, each candidate's effects beyond its target must be predicted before selection.

\paragraph{Learning cross-dimensional editing effects.}
\label{sec:method:predictor}
For each candidate in \(\mathcal{A}_t\), we predict gains and regressions hidden by scalar rewards. Following model-based action prediction~\cite{deisenroth2011pilco,chua2018pets,janner2019mbpo}, we learn score changes rather than image transitions. Unlike diffusion-guidance critics~\cite{ecgdiff2026} or post-edit scorers~\cite{editscore2026}, \(\phi\) evaluates actions before execution. Structural features \(u_t(a)\) encode the region, action type, and an observed-history delta:
\begin{equation}
\label{eq:phi}
\phi:\; (x_t,\;s_t,\;a,\;u_t(a))\;\longmapsto\;(\widehat\Delta,\;\widehat h,\;\widehat\sigma),
\end{equation}
where separate heads estimate quality changes \(\widehat\Delta\in\mathbb{R}^{d}\), hard-pass probabilities \(\widehat h\in[0,1]^{|H|}\), and a residual indicator \(\widehat\sigma\in[0,1]\). This separates continuous quality from binary requirements; the auxiliary output only breaks ranking ties and is not calibrated confidence.

Editing effects depend on the action and current state. Frozen CLIP encoders~\cite{radford2021clip,dosovitskiy2020vit} represent the image and action text; scores contextualize quality, while structural cues describe edit scope and recent changes. A shared MLP fuses these inputs for state-conditioned prediction. Recent score changes encode compact history; fuller textual memory informs diagnosis and proposals.

We train offline on observed editing outcomes, keeping the image model fixed. For an executed record with observed scores \(\widetilde{s}_{t+1}\) and hard flags \(\widetilde h\), let \(\Delta=\widetilde{s}_{t+1}-s_t\). Huber regression~\cite{huber1964robust} learns score changes, binary cross-entropy supervises hard-pass probabilities, and an auxiliary loss targets normalized regression error:
\begin{equation}
\label{eq:predictor-training}
\begin{aligned}
\mathcal L_\phi={}&\frac{1}{d}\sum_j\ell_{\mathrm{Huber}}(\widehat\Delta_j,\Delta_j)\\
&+\frac{\lambda_h}{|H|}\sum_k\ell_{\mathrm{BCE}}(\widehat h_k,\widetilde h_k)
+\lambda_\sigma|\widehat\sigma-z|,\\
z={}&\operatorname{stopgrad}\!\left[\min\!\left(1,\frac{1}{Sd}\sum_j|\widehat\Delta_j-\Delta_j|\right)\right].
\end{aligned}
\end{equation}
\(S\) is the score-range width, and \(\lambda_h,\lambda_\sigma\) weight auxiliary tasks; \(\operatorname{stopgrad}\) blocks gradients through the residual target. Predicted changes guide ranking, and hard-pass probabilities guide screening.

\paragraph{Constraint-aware selection and outcome verification.}
\label{sec:method:plan}

Using these candidate predictions, we screen preservation risks before ranking gains. Scalarization ranks objectives~\cite{roijers2013multiobjective} but neither enforces preservation~\cite{posterreward2026} nor prevents reward exploitation~\cite{pgot2026,warm2024}. Because anticipated effects may differ from realized outcomes, the selected edit is verified against preservation requirements after execution.

Let \(\mathcal{D}_t\) denote dimensions implicated by high-priority problems. Dimensions enter the protected set \(\mathcal{P}_t\) when their initial or accepted scores reach \(\theta_j\). Candidate \(a^{(i)}\) passes if \(\widehat h_k^{(i)}\ge\tau_h\) for all hard requirements and \(\widehat\Delta_j^{(i)}\ge-\varepsilon\) for all protected dimensions, with hard-pass threshold \(\tau_h\) and predicted-loss tolerance \(\varepsilon\). For the screened set \(\mathcal{F}_t\),
\begin{equation}
\label{eq:priority}
\rho(a^{(i)}) =
\begin{cases}
\displaystyle\sum_{j=1}^{d} w_j(\mathcal{D}_t)\widehat{\Delta}^{(i)}_j, & a^{(i)}\in\mathcal{F}_t, \\
-\infty, & \text{otherwise}.
\end{cases}
\end{equation}
where \(w_j(\mathcal{D}_t)\) upweights target dimensions and multiplies signed changes, including predicted losses. We maximize \(\rho\) over \(\mathcal{F}_t\). The recorded implementation sorts equal priorities by larger \(\widehat\sigma\); this favors a larger predicted residual, not greater reliability. If all candidates are vetoed, their priorities are all \(-\infty\), and the same residual ordering determines the fallback. This exception offers no feasibility guarantee; exact defaults and target mapping appear in Appendix~\ref{sec:app:implementation_audit}.

\phantomsection
\label{sec:method:act}
The selected action yields \(\widetilde{x}_{t+1}=\mathcal{T}(x_t,a_t)\) through the fixed image model. We verify this output, reverting the image and scores if any protected score falls below \(\theta_j-\gamma\), with observed tolerance \(\gamma\); otherwise the candidate is accepted. Binary hard flags alone do not trigger rollback. Screening limits predicted \emph{relative} loss; verification checks an \emph{absolute} floor. This floor sets a minimum accepted score rather than locking protected dimensions to their best observed score values. Gains cannot override threshold violations, but acceptance does not guarantee monotonic improvement.

\phantomsection
\label{sec:method:memory}
Both accepted and rejected attempts update memory, maintaining protection requirements and failed-action signatures. The retained image and updated memory feed the next diagnosis, allowing rejected edits to inform future proposals without changing the image. In the reported advertising execution, rejection does not restore prompt changes; image retention therefore does not restore the complete controller state. Public supplied-image runs instead keep the original instruction as evaluation context. These execution boundaries are detailed in Appendix~\ref{sec:app:implementation_audit}.


\section{Experiments}
\label{sec:experiments}

We ask: does outcome-aware planning improve on feedback-driven refinement; can editing effects be predicted before execution; and do aggregate gains preserve individual requirements? Main results assess refinement, component analysis examines prediction and retention, and cross-dimensional analysis tracks gains and losses. Repeatability and human agreement assess measurement reliability.

\subsection{Experimental Setup}
\label{sec:exp:setup}

\paragraph{Datasets.}
Public benchmarks test supplied-image editing; Ads-100 tests commercial refinement. GIE-Bench~\cite{giebench2025} includes 50 sampled tasks across ten edit types, assessing instruction fulfillment; Complex-Edit~\cite{complexedit} includes 50 across C2/C4/C6 (two/four/six atomic edits). Ads-100 contains 100 advertising tasks in over ten product categories, covering product, brand, text, and design.

\paragraph{Metrics.}
Avg15 averages fifteen $[0,10]$ scores; own-seed changes measure refinement. Four-check passes, dimension-wise changes, and joint dominance assess preservation. GIE-Bench uses MCQ and non-edit-region CLIP similarity; Complex-Edit uses full-image similarity and Avg15 change.

\begin{table*}[t]
\centering
\caption[Ads-100 refinement under fixed gpt-image-1.]{\textbf{Ads-100 refinement under fixed gpt-image-1.} Avg15 is the mean of fifteen $[0,10]$ scores; change is from each run's own seed. Final scores and hard passes use each method's available samples ($n$), with up to eight editing rounds. Bold marks the highest observed score, change, or hard-pass rate within each block, not statistical significance. Seeds, completed sets, and costs are not fully matched.\protect\footnotemark}
\label{tab:main-ads}
\small
\setlength{\tabcolsep}{4pt}
\renewcommand{\arraystretch}{1.16}
\begin{NiceTabular*}{\textwidth}{@{\extracolsep{\fill}}lrrcrr@{}}
\CodeBefore
  \rowcolor{lamptableheader}{1}
  \rowcolor{lamptableshade}{3,6}
\Body
\toprule
\textbf{Method} & $\boldsymbol{n}$ & \textbf{Avg15} $\uparrow$ & \textbf{Change [95\% CI]} $\uparrow$ & \textbf{Hard passes} & \textbf{Cost (\$)} \\
\midrule
Single-shot (Loop seed) & 100 & 8.75 & Reference & 94/100 & 0.055 \\
\midrule
\multicolumn{6}{@{}l}{\textit{Unconditioned generation}} \\
BoN, $K=8$ & 100 & 8.94 & -- & \textbf{100/100} & 0.440 \\
BoN, $K=16$ & 100 & \textbf{8.96} & -- & \textbf{100/100} & 0.880 \\
\midrule
\multicolumn{6}{@{}l}{\textit{Editing strategies (regeneration allowed)}} \\
SLD~\cite{wu2024sld} (adapted) & 93 & 8.24 & $-0.430\;[-0.543,-0.325]$ & 81/93 & 0.504 \\
Single-step edit & 100 & \textbf{8.81} & $\mathbf{+0.048}\;[+0.009,+0.088]$ & 94/100 & 0.118 \\
Scalar-reward loop & 98 & 8.13 & $-0.604\;[-0.721,-0.496]$ & 77/98 & 0.527 \\
Loop & 100 & 8.61 & $-0.136\;[-0.210,-0.067]$ & 94/100 & 0.559 \\
\midrule[0.5\lightrulewidth]
LAMP & 92 & 8.76 & $+0.040\;[-0.021,+0.105]$ & \textbf{91/92} & 0.687 \\
\bottomrule
\end{NiceTabular*}
\end{table*}
\edef\lampadsfootnotenumber{\number\value{footnote}}

\paragraph{Models.}
All strategies generate and edit with fixed gpt-image-1. Claude Opus 4.7 provides fifteen rubric scores, four binary outcomes, and explanations; Claude Sonnet 4.6 supports diagnosis and proposals. GIE-Bench's MCQ judge also uses Opus 4.7, with a separate prompt and no rubric scores. The offline prompted predictor baseline is separately archived as Opus 4.8 (V8), not the Opus 4.7 output evaluator. These are reported model labels; exact date-locked endpoint identifiers are not available, so the predictor comparison is not a controlled version ablation.

\paragraph{Baseline.}
\label{sec:method:variants}
Single-shot measures unrefined quality; best-of-$K$ (BoN, $K\in\{8,16\}$) tests resampling versus editing. Adapted SLD~\cite{wu2024sld} uses feedback-guided correction; single-step editing tests one-step sufficiency. The scalar-reward loop uses only Avg15, omitting dimension-wise feedback. Loop uses severity-first revision without prediction or protection, following feedback-guided editing~\cite{lin2026jarvisevo,scpe2026}; LAMP adds predictive selection and protected-score checks.

\paragraph{Implementation details.}
Runs allow up to eight rounds on Ads-100 and four on public benchmarks. LAMP constructs up to five candidates for the three highest-priority problems. Retained code defaults use $\theta_j=7.5$ for protection, $\tau_h=0.5$ and $\varepsilon=0.3$ for screening, and $\gamma=0.5$ for verification; complete per-run overrides are not archived. Offline predictor evaluation splits 797 records from 100 task IDs into 70/15/15 task IDs (seed 42), yielding 558/119/120 train/validation/test records. The common-test variants use 120 edits from 15 held-out tasks; metrics are MAE and mean per-dimension Spearman, with a same-test zero-change baseline. V2 uses a different split and is reported separately. Online Ads-100 includes 64/15/13 tasks in these train/validation/test ID sets; its deployed checkpoint is not recoverable, so the full online cohort is not a held-out-task generalization test. Editing-change 95\% intervals use 5000 trajectory bootstrap resamples~\cite{efron1979bootstrap}. The image model and evaluator are fixed, but seeds, completed sets, and costs are not fully matched.\footnotetext[\lampadsfootnotenumber]{\hypertarget{Hfootnote.\lampadsfootnotenumber}{}Change: own-seed; --: N/A. CI: 5000 bootstrap resamples. Hard passes: four flags; cost: nominal fee/image.}\footnote{Training and evaluation settings appear in Appendices~\ref{sec:app:implementation} and~\ref{sec:app:results}; code will accompany release.}

\subsection{Main Results}
\label{sec:exp:main}

Across advertising refinement and editing benchmarks, LAMP's observed advantages are task-dependent: less degradation and higher completion-conditioned instruction accuracy do not imply uniform gains in quality, completion, or preservation. We distinguish selective refinement from unrestricted resampling.

\textbf{LAMP's advantage is lower observed degradation, not uniformly higher image quality.} As reported in Table~\ref{tab:main-ads}, LAMP achieves a mean Avg15 change of $+0.040$ on Ads-100, whereas Loop and the scalar-reward loop yield $-0.136$ and $-0.604$, respectively. Its 95\% bootstrap interval nevertheless spans $-0.021$ to $+0.105$ and includes zero; single-step editing achieves a comparable gain of $+0.048$. Of the 92 retained LAMP outputs, 91 pass all four binary checks. Beyond these aggregate measures, Figure~\ref{fig:joint-outcomes} shows a joint collapse rate of $4.3\%$ for LAMP, below Loop's $9.0\%$: fewer observed final vectors lose without gaining in any dimension. This connects the main comparison to cross-dimensional regression control, while the mixed outcomes examined in \S\ref{sec:exp:hacking} distinguish avoiding joint collapse from preserving every requirement.

\begin{figure}[t]
\centering
\includegraphics[width=0.6\linewidth]{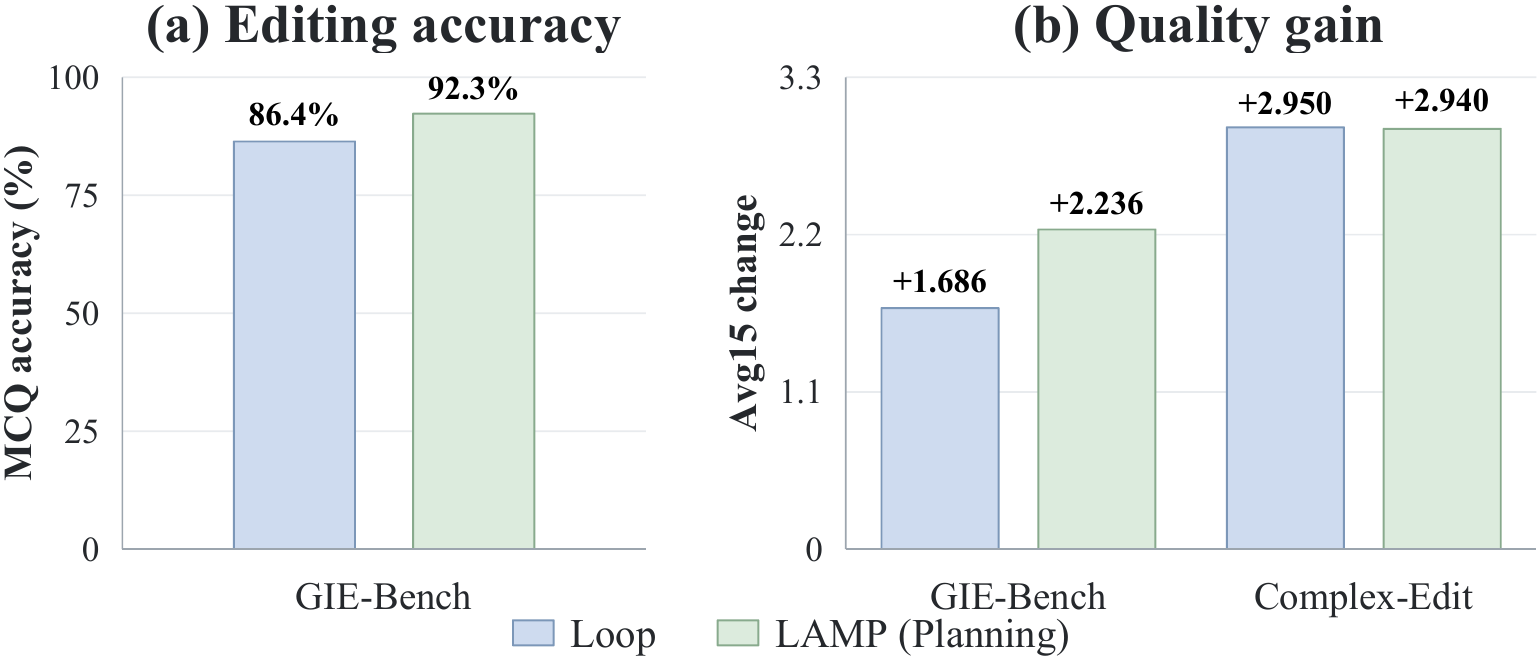}
\caption{\textbf{Supplied-image editing with fixed gpt-image-1, up to four rounds.} (a): completion-conditioned GIE-Bench MCQ accuracy (\%): Loop 38/44 and LAMP 36/39 correct/completed, each from 50 assigned tasks. (b): mean seed-to-final Avg15 change (score points). Complex-Edit has 47/45 completed tasks for Loop/LAMP. Bars use method-specific cohorts, not paired significance tests.}
\label{fig:public-editing}
\end{figure}

\textbf{Completion-conditioned accuracy and source preservation remain distinct outcomes.} As illustrated in Figure~\ref{fig:public-editing}, GIE-Bench MCQ accuracy is $92.3\%$ for LAMP (36/39 completed tasks) and $86.4\%$ for Loop (38/44). Each method was assigned 50 tasks: LAMP has fewer completed and fewer observed correct outputs, so its higher conditional accuracy does not establish higher end-to-end success. Unavailable outcomes are not imputed, and their per-task causes are not recoverable from the summaries. Rubric gains follow the conditional-accuracy ordering, but source similarity does not: LAMP's non-edit-region CLIP similarity is $0.862$, below Loop's $0.869$. On Complex-Edit, overall rubric gains are nearly identical, while LAMP again has lower CLIP similarity. These descriptive results require separate assessment of completion, successful modification, and source fidelity.

\textbf{Resampling remains competitive when replacing the image is acceptable.} BoN achieves final Avg15 scores of $8.94$ with eight samples and $8.96$ with sixteen, both above LAMP's $8.76$. Because BoN does not condition on the supplied image, it serves as a generation reference rather than a baseline for the public supplied-image editing tasks.\phantomsection\label{sec:exp:compute} Nominal API accounting for these configurations places LAMP's fee at $\$0.687$, above the $\$0.440$ for BoN with eight samples, so cost efficiency remains unestablished. The distinction is therefore between selective refinement and generating a higher-scoring replacement, not superiority on every metric. These comparisons remain descriptive because initial images, completed sets, and costs are not fully matched.

\subsection{Prediction and Revision Analysis}
\label{sec:exp:ablation}

The component study examines learnable editing effects alongside post-edit rejections and seed-dependent outcomes. Offline V1.1 prediction results and online LAMP trajectories are separate studies: the deployed checkpoint cannot be identified sufficiently to attribute the online results to V1.1. The Loop--LAMP comparison also changes predictive selection and protection together. Isolating these mechanisms requires matched online runs in a prediction-on/off by protection-on/off design; no such factorial experiment is reported.

\begin{figure}[t]
\centering
\includegraphics[width=0.6\linewidth]{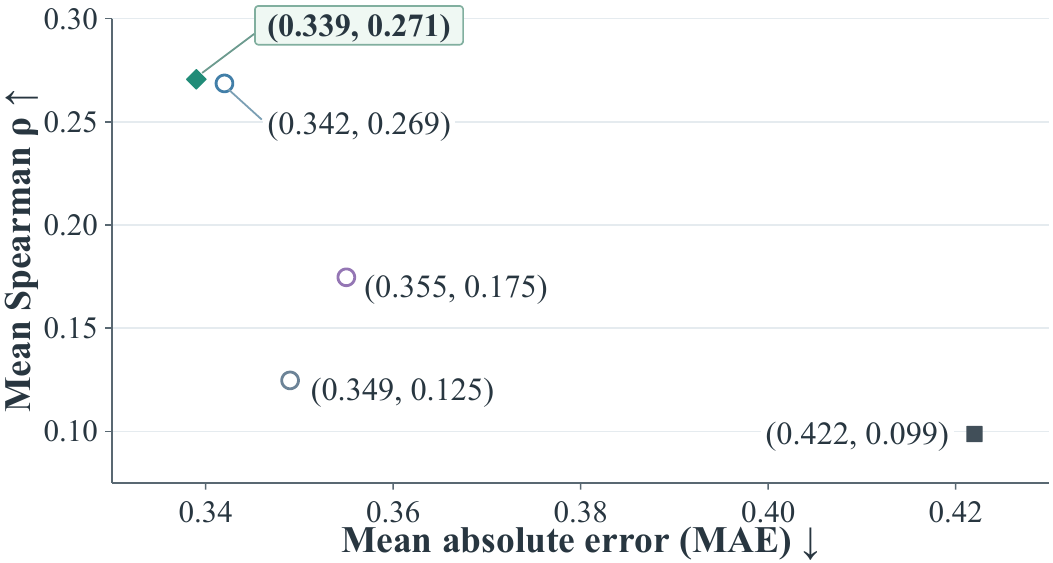}
\caption{\textbf{Action-effect prediction.} Plotted variants use 120 edits from 15 held-out tasks in the 70/15/15 task-ID split of 797 records. \textcolor[HTML]{218C78}{$\blacklozenge$}: full predictor with bounding-box, action-type, and previous-score-change features; \textcolor[HTML]{427FA8}{$\circ$}: action text removed, other inputs retained; \textcolor[HTML]{9476B4}{$\circ$}: per-dimension heads without a shared trunk; \textcolor[HTML]{6C879C}{$\circ$}: basic inputs without structural augmentation; \textcolor[HTML]{414F59}{$\blacksquare$}: prompted Opus 4.8 heuristic. Lower MAE and higher mean per-dimension Spearman $\rho$ are better; labels show (MAE, $\rho$). The same-test zero-change baseline has MAE $0.342$ and undefined $\rho$, so it is tabulated in Appendix~\ref{sec:app:phi_ablation} rather than plotted. No repeated-run or task-cluster interval is available.}
\label{fig:predictor-ablation}
\end{figure}

\textbf{Structural augmentation improves observed rank correlation, with only a small MAE advantage over zero prediction.} As illustrated in Figure~\ref{fig:predictor-ablation}, V1.1 reaches mean per-dimension Spearman $0.271$ on 120 edits from 15 held-out tasks, versus $0.125$ for basic inputs and $0.269$ without action text. Its MAE $0.339$ is lower than prompted Opus 4.8's $0.422$, but only $0.8\%$ lower than the same-test zero-change baseline ($0.342$), using unrounded values. Excluding CTA clarity from the metric removes that small advantage (MAE $0.323269$ versus zero-change $0.323155$). Separate per-dimension heads also yield lower correlation than the shared trunk. These observed comparisons support the combined representation of edit scope, action type, and recent changes, not an individual feature contribution or statistical significance. They do not establish that action text is generally unnecessary.

MAE and cross-record correlation characterize executed edits, not the relative quality of candidates at a common image state. Records within the 15 test tasks are correlated, and repeated-run and task-cluster intervals are unavailable. Average error can conceal underestimated losses near a protection threshold. Direct selection validation requires outcomes for multiple candidates at the same retained state; offline prediction alone establishes neither screening guarantees nor optimal action choice. Mixed-source V2 is excluded from the common-test comparison: its metrics use 391 different test records, and its training split contains 64 of the common-test records (Appendix~\ref{sec:app:phi_ablation}).

\textbf{Predictive screening does not replace verification of realized outcomes.} LAMP rejects 222 of 718 attempts, giving a rejection rate of $30.9\%$. Substituting the last attempted scores for the final retained scores in an endpoint replay yields mean change $-0.180$, rather than the retained-state $+0.040$. This illustrates the distinction between attempted and retained outcomes, not a causal rollback benefit: subsequent actions were not regenerated from the substituted states. Rejection is uneven across routes, reaching $62.6\%$ for local edits and $17.8\%$ for prompt rewrites. Localized intent does not ensure preservation by a black-box editor, although policy-selected defects and states prevent interpreting these rates as intrinsic route safety.

\textbf{The near-zero mean conceals opposite trends across initial quality.} A post-hoc split at the median seed Avg15 gives a mean gain of $+0.197$ for 45 below-median images and a loss of $0.110$ for the other 47. Their respective 95\% bootstrap intervals lie above and below zero. Meanwhile, 85 of the 92 trajectories exhaust all eight rounds, so additional attempts should not be treated as accepted progress. Together, these observations motivate testing stopping rules conditioned on retained quality in future editing systems rather than assuming a uniform revision budget is beneficial. The association does not distinguish task difficulty, bounded-score effects, or regression to the mean.

\subsection{Cross-Dimensional Trade-offs}
\label{sec:exp:hacking}

To distinguish quality improvement from preservation, we examine how entire score vectors change from the initial image. This exposes losses that Avg15 can conceal and clarifies the boundary between avoiding joint deterioration and achieving loss-free refinement.

\begin{figure}[t]
\centering
\includegraphics[width=0.6\linewidth]{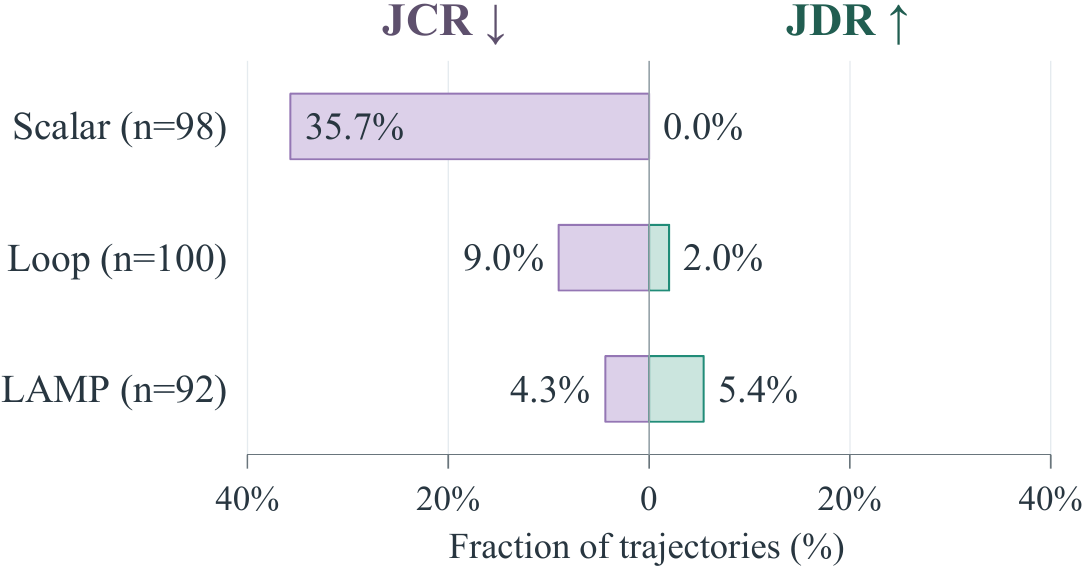}
\caption{\textbf{Joint outcomes on Ads-100.} Horizontal axis: fraction of trajectories (\%). JCR (left, lower is better) means the seed dominates the final vector; JDR (right, higher is better) means the reverse. Exact fifteen-dimensional scores are compared without tolerance. Denominators are Scalar 98, Loop 100, and LAMP 92; equal vectors count toward neither rate. Cohorts are not paired.}
\label{fig:joint-outcomes}
\end{figure}

\textbf{Avoiding joint collapse does not guarantee loss-free refinement.} Following PG-OT~\cite{pgot2026}, Joint Domination Rate (JDR) measures how often the final vector Pareto-dominates the seed, while Joint Collapse Rate (JCR) measures the reverse. Dominance requires no loss and at least one gain across fifteen dimensions; comparisons use exact stored scores without tolerance, and equal vectors count toward neither rate. As illustrated in Figure~\ref{fig:joint-outcomes}, LAMP's JCR is $4.3\%$, below Loop's $9.0\%$ and the scalar loop's $35.7\%$. Yet only five of the 92 LAMP outputs jointly dominate their seeds. A lower collapse rate does not imply loss-free improvement across requirements.

\textbf{Most higher-average outputs still lose at least one quality dimension.} LAMP produces mixed gains and losses in 81 of its 92 trajectories. Even among the 47 trajectories with positive Avg15 change, 42 lose at least one dimension. Evaluator-defined CTA clarity illustrates this trade-off: its mean score increases by $1.551$, while layout following declines by $0.372$ and style following by $0.310$, with scene following also declining. The separate human study finds negative CTA correlation ($\rho=-0.21$), so this is a proxy-score gain, not verified improvement in human-perceived communication. Loop exhibits the same qualitative tension between CTA scores and losses in composition, layout, and style. These patterns show why communication quality and preservation of an approved design must be assessed separately. They are compatible with floor-based acceptance, which permits losses relative to the seed while protected scores remain above their minimum; co-occurrence does not establish causation by CTA-directed actions.

\begin{figure}[!htb]
\centering
\includegraphics[width=0.6\linewidth]{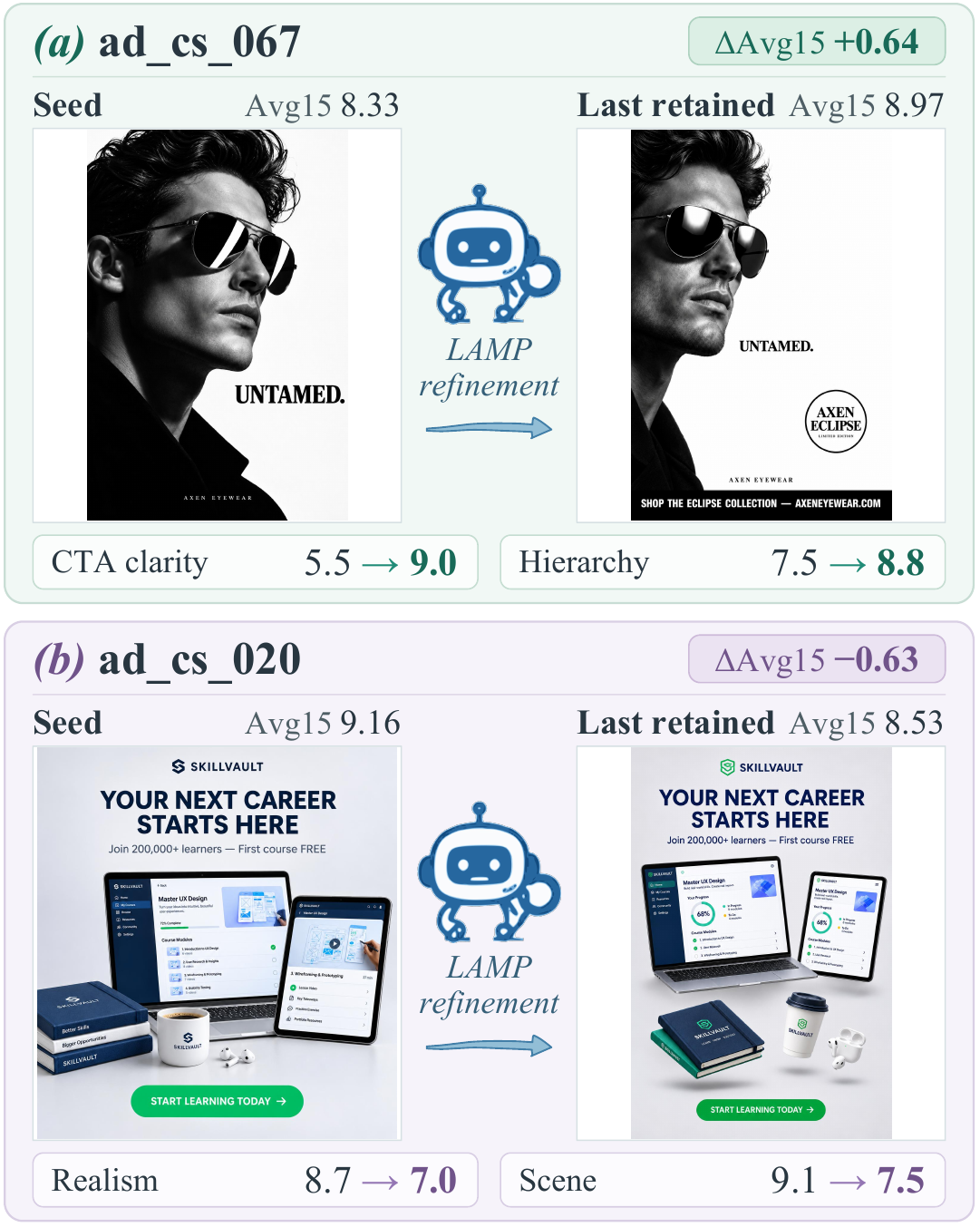}
\caption{\textbf{Qualitative examples of LAMP refinement on Ads-100.} Panels compare seed and last-retained images: (a) CTA clarity and visual hierarchy improve, with Avg15 change $+0.64$; (b) realism and scene following decline, with Avg15 change $-0.63$. Changes span full trajectories, not individual edits; rejected outputs are not shown. Selected cases show evaluator judgments, not causal effects or outcome frequencies.}
\label{fig:failure}
\end{figure}

\phantomsection\label{sec:exp:qualitative}
Figure~\ref{fig:failure} shows seed and last-retained images; intermediate records from these trajectories illustrate why predicted effects and observed retention can diverge. At attempt six of \texttt{ad\_cs\_067}, shrinking and moving a circular badge is followed by a layout gain of $1.6$ points, well above the predicted $0.161$, and the output is retained. At attempt six of \texttt{ad\_cs\_020}, a prompt rewrite targets consistent shadows. The predictor anticipates only a $0.202$-point realism loss, but the observed score falls from $7.8$ to $6.5$, triggering rollback even though all four binary checks pass. Both attempts underestimate change magnitude; the second also demonstrates that passing binary requirements is insufficient for score preservation. These selected examples illustrate prediction--outcome discrepancies, not optimal choice among unexecuted candidates.

\subsection{Evaluator Reliability}
\label{sec:exp:reliability}

We assess the evaluator through repeated scoring and human comparison in the image refinement setting. The results show high repeatability and binary-constraint agreement, with stronger human alignment for overall quality than for pooled dimension scores. These complementary tests characterize the stability of editing feedback and its correspondence with human assessment.

\begin{figure}[t]
\centering
\includegraphics[width=0.6\linewidth]{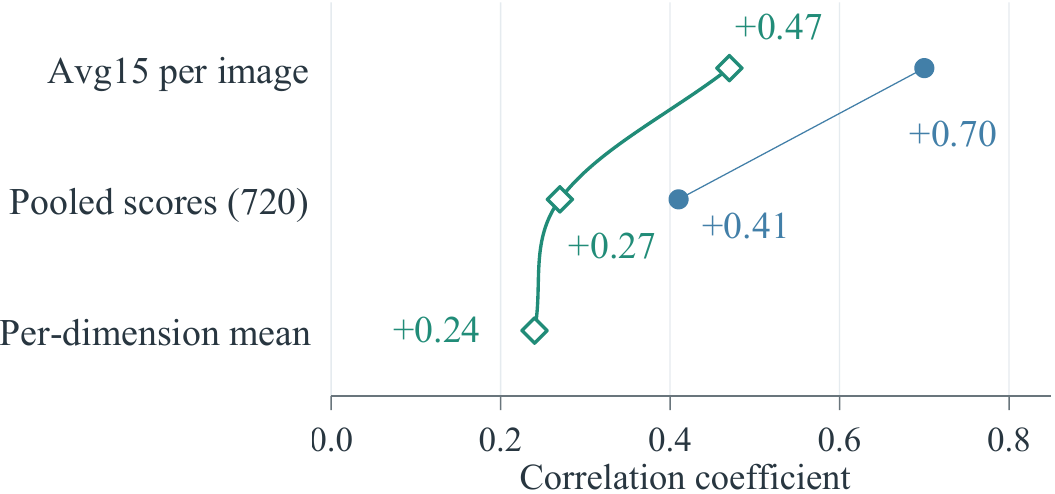}
\caption{\textbf{Human--evaluator alignment.} Opus 4.7 scores are compared with the per-image, per-dimension medians of four annotators on 48 images. \textcolor[HTML]{427FA8}{$\bullet$}: Pearson $r$; \textcolor[HTML]{218C78}{$\lozenge$}: Spearman $\rho$. Rows show correlations for per-image Avg15 and 720 pooled dimension scores, followed by mean Spearman $\rho$ across the fifteen dimensions. Correlation measures association, not absolute calibration.}
\label{fig:evaluator-alignment}
\end{figure}

\begin{table}[t]
\centering
\caption[Human--evaluator agreement on binary constraints.]{\textbf{Human--evaluator agreement on binary constraints.} Four annotators and Opus 4.7 ($E$) assess the same 48 images. Columns report mean human pairwise agreement and $E$'s agreement with strict human-majority labels recomputed from the four annotations; percentages measure agreement, not violation-detection sensitivity.\protect\footnotemark}
\label{tab:constraint-agreement}
\small
\setlength{\tabcolsep}{4pt}
\renewcommand{\arraystretch}{1.16}
\begin{NiceTabular*}{\linewidth}{@{\extracolsep{\fill}}lrr@{}}
\CodeBefore
  \rowcolor{lamptableheader}{1}
\Body
\toprule
\textbf{Constraint} & \textbf{Human pairs} & \textbf{Majority vs.} $E^{\dagger}$ \\
\midrule
Logo integrity & 94.4\% & 95.8\% \\
Text legality & 100.0\% & 100.0\% \\
Product identity & 96.9\% & 97.9\% \\
Brand compliance & 100.0\% & 95.8\% \\
\bottomrule
\end{NiceTabular*}
\end{table}
\footnotetext{Human pairs: mean over six pairs on 48 images. $^{\dagger}$Recomputed pass requires at least three of four votes; the single 2--2 logo tie is counted as non-pass. This reproduces the archived percentages; the historical tie policy was not documented.}

\textbf{Repeated evaluation produces stable feedback under the tested configuration.} Scoring 91 images five times at temperature $0.1$ yields a mean ICC(2,1) of $0.928$~\cite{shrout1979icc,koo2016icc}, with dimension-wise values ranging from $0.876$ to $0.984$ across the fifteen evaluated quality dimensions. Binary checks are unanimous in $99.5\%$ of cases. Repeated-call consistency supports these scores as repeatable refinement feedback; human comparison separately assesses alignment with intended requirements.

\textbf{Aggregate scores align better than pooled dimension scores, with high binary agreement.} Four annotators, comprising one author and three external volunteers, evaluate the same 48-image assignment block from a 200-image pool: 24 Ads-100, sixteen Complex-Edit, and eight GIE-Bench images. The interface does not display method labels or evaluator scores, but a complete blinded-study protocol is not archived and image order is shared across annotators. As shown in Figure~\ref{fig:evaluator-alignment}, Avg15 correlates with the human reference at Pearson $r=0.70$ and Spearman $\rho=0.47$, using per-dimension human medians. Pooling all 720 dimension scores yields lower correlations of $r=0.41$ and $\rho=0.27$, indicating closer alignment at the aggregate level on this subset. Table~\ref{tab:constraint-agreement} further reports agreement with human majorities ranging from $95.8\%$ to $100\%$ across the four binary requirements. These results distinguish aggregate quality alignment from binary agreement; individual dimensions vary, as discussed below.

This aggregate correspondence coexists with dimension-specific disagreement in preferences. Logo preservation reaches Spearman $\rho=0.64$, whereas CTA clarity and person preservation have negative correlations of $-0.21$ and $-0.48$, respectively. Human Krippendorff's $\alpha$ is also low at $0.146$~\cite{hayes2007reliability}, rising to $0.158$ when the evaluator is included. In addition, evaluator Avg15 exceeds the human median by $0.68$ points, distinguishing correlation from absolute calibration. These findings support repeatable proxy feedback and aggregate human correspondence, while identifying dimensions that need targeted calibration. Predicting score changes can cancel constant offsets, but does not resolve content-dependent preference differences.

\section{Discussion and Limitations}
\label{sec:discussion}

\textbf{Predictive signal is not yet evidence of better candidate selection.} The offline predictor exhibits positive cross-record rank correlation, but its MAE advantage over zero-change prediction is only $0.8\%$ and disappears when CTA clarity is excluded from the metric. This distinction motivates measuring candidate ranking at common image states rather than treating average prediction error as policy quality. Verification addresses a separate decision: floor-based retention permits losses above the minimum accepted score, explaining mixed gains and losses. A matched prediction-on/off by protection-on/off experiment is needed to separate selection from retention; neither the combined Loop--LAMP comparison nor endpoint replay supplies that causal evidence.

\textbf{A useful revision budget depends on what remains to improve.} The opposite trends across seed-quality groups suggest that more attempts are not equally beneficial for all inputs. This motivates quality-conditioned stopping and explicit priorities for acceptable trade-offs instead of a uniform iteration limit. The current association does not isolate bounded-score effects or task difficulty, but identifies a concrete question for future evaluation: when does another edit offer enough expected benefit to justify its preservation risk and additional cost?

\textbf{Modification, completion, and preservation require complementary evidence.} Higher completion-conditioned GIE-Bench accuracy coexists with fewer observed correct outputs and lower source similarity. Repeatable evaluator scores also show uneven human alignment, including negative CTA correlation. A stable proxy can measure a different preference from the one intended~\cite{pan2022misspecification,gao2022overoptimization}; targeted human assessment of changed and protected attributes would complement aggregate scores. The online cohort overlaps the predictor data pool, and the deployed checkpoint is not verified, so unseen-task generalization remains unestablished. Additional editors, matched seeds and budgets, and held-out-task reruns are needed. Training on non-reverted records also leaves failed interventions underrepresented; residual-based fallback and incomplete advertising prompt rollback further limit reliability (Appendix~\ref{sec:app:implementation_audit}). These boundaries constrain interpretation of the reported results, rather than providing evidence that proposed corrections already improve them.

\section{Conclusion}
\label{sec:conclusion}

We introduced \ourmethod{}, a framework that separates which edit to attempt from which image to retain under a fixed black-box image model. A separate offline study finds positive rank correlation in action-effect estimates but only a small MAE advantage over zero-change prediction. Available online cohorts show less mean degradation than tested iterative baselines and task-dependent completion--accuracy--preservation trade-offs; they do not isolate prediction from retention or establish unseen-task generalization. The results motivate evaluating both intended modifications and their effects on satisfactory content, with predictive planning and observed verification serving complementary, separately testable roles.

\FloatBarrier

{
    \small
    \bibliographystyle{ieeenat_fullname}
    \bibliography{refs}
}

\clearpage
\appendix
\counterwithin{table}{section}
\counterwithin{figure}{section}
\counterwithin{equation}{section}
\section{Implementation Details}
\label{sec:app:implementation}

\subsection{Structured Diagnosis}
\label{sec:app:diagnosis}

Given the current image \(x_t\), scores \(s_t\), hard-constraint flags \(h_t\), evaluator rationale \(r_t\), and memory \(M_t\), the \emph{Diagnose} module outputs a list of structured problems
\[
P_t = \{p_1, p_2, \ldots, p_m\}, \qquad p_j = \big\langle d_j,\, \sigma_j,\, b_j,\, \mathcal{H}_j,\, \mathcal{R}_j \big\rangle,
\]
where \(d_j\) is the affected dimension (or hard-constraint identifier), \(\sigma_j \in [0,1]\) is the severity, \(b_j\) is an optional region hint parsed from \(r_t\), \(\mathcal{H}_j\) is a short list of candidate root-cause hypotheses, and \(\mathcal{R}_j \subseteq \{1,\ldots,d\}\) lists co-located dimensions potentially sharing the root cause.

The diagnosis prompt requests structured findings, shared-cause hypotheses, and duplicate merging. The response is parsed into typed problem records, sorted by severity, and truncated to a maximum count. Duplicate merging and cause hypotheses are generated within the prompt rather than by separate rule-based stages; region and cause fields remain model-proposed cues.

\subsection{Predictor Architecture}
\label{sec:app:predictor}

A frozen CLIP ViT-B/16 vision encoder~\cite{radford2021clip,dosovitskiy2020vit} encodes \(x_t\); a frozen CLIP text encoder encodes a templated textual description of the action \(a\); scores \(s_t\) are linearly projected to a 64-dimensional embedding. The embeddings are concatenated and passed through an MLP trunk with hidden dimensions 512 and 256, GELU activations~\cite{hendrycks2016gelu}, and dropout~\cite{srivastava2014dropout}, feeding three heads: regression (\(\widehat{\Delta}\)), hard-constraint classification (\(\widehat{h}\)), and an auxiliary residual indicator (\(\widehat{\sigma}\)). Total trainable parameters are \(<\!10\)M. The V1.1 configuration additionally incorporates structural features (bounding box, action type, and previous-round score delta); Figure~\ref{fig:phi_arch} shows the corresponding input streams. The full ablation appears in Appendix~\ref{sec:app:phi_ablation}.

\begin{figure}[!hb]
\centering
\includegraphics[width=1\linewidth]{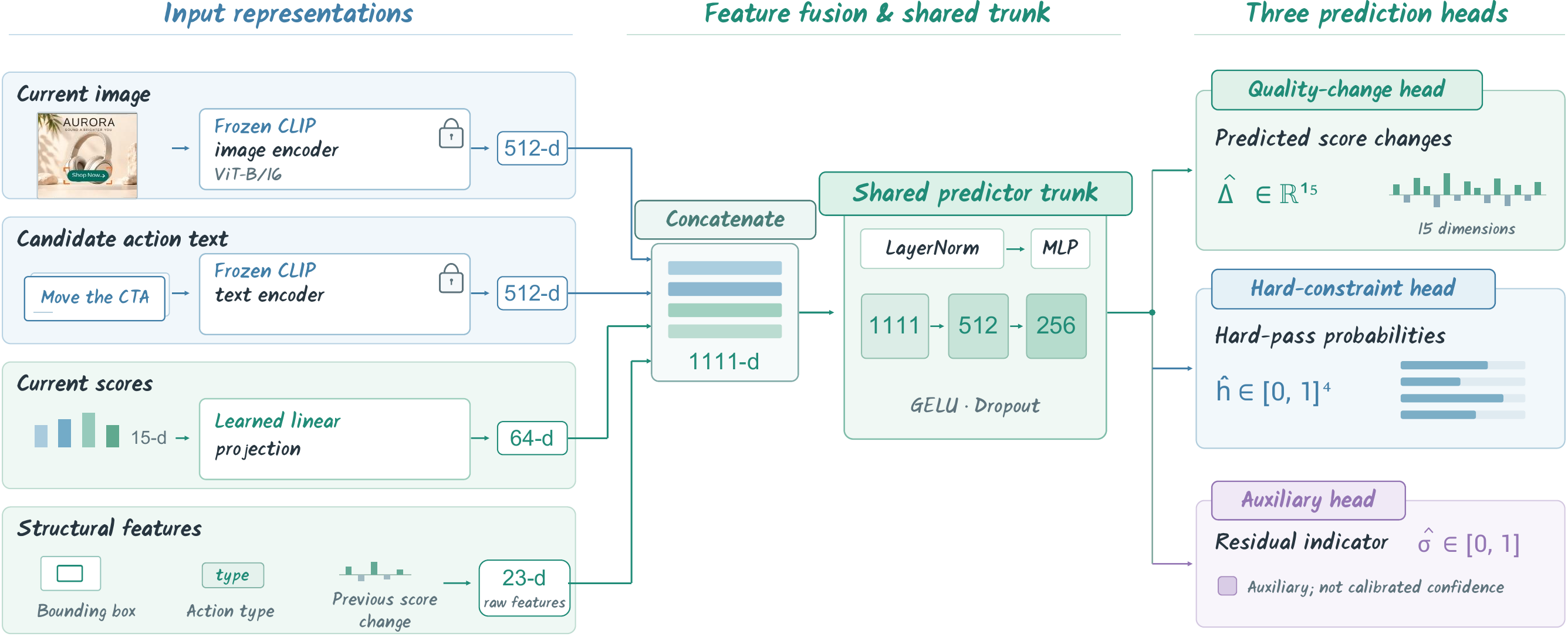}
\caption{\textbf{Predictor inputs and heads.} Image and text CLIP features (512 each), a learned score projection (64), and raw structural features (23) form a 1111-dimensional input. The third head is a residual-based auxiliary indicator, not calibrated confidence.}
\label{fig:phi_arch}
\end{figure}

\subsection{Candidate Construction}
\label{sec:app:candidates}

The proposer uses up to \(N=5\) candidates for the three top-severity problems. One slot is reserved for regeneration, and the remaining slots allocate at least one proposal per problem before truncation. An LLM selects each action type and constructs its instruction. Proposals matching known-bad signatures are filtered; no additional CLIP-cosine deduplication is applied. An empty filtered pool terminates the sample, whereas a nonempty, all-vetoed pool triggers the ranking fallback.

\subsection{Action Routing and Memory}
\label{sec:app:routing}

On Ads-100, local actions are dispatched to the editor, while regeneration and prompt rewriting use the generator with an updated prompt. Region-guided local editing may involve crop editing and a global pass, so one action can require multiple API calls. Public supplied-image runs instead route rewrite and regeneration proposals through instruction-conditioned editing of the current image; they do not use unconditioned replacement generation. All attempted outputs are evaluated before acceptance. Rejected outputs remain recorded but are excluded from predictor training. Memory carries preservation requirements and prior failures as textual guidance rather than pixel-level locks.

Memory \(M_t\) stores three structures: (i)~the \emph{trajectory}, a list of \((p_t, a_t, \Delta s_t)\) tuples at the current sample; (ii)~\emph{cross-dim delta statistics}, a running record of how actions of each type at each region have historically affected each dimension; and (iii)~the \emph{protected registry} \(\mathcal{P}_t\) with thresholds \(\theta_j\). The first two inform Diagnose and Plan; the third gates Plan's priority (Eq.~\ref{eq:priority}) and Act's instructions.

\subsection{Variant Configurations}
\label{sec:app:variants}

\textbf{Loop} uses severity-first proposal and execution without predictive ranking or a protected registry. \textbf{LAMP} adds both mechanisms, with fallback and image-only rollback as in \S\ref{sec:method}. Their comparison evaluates the combined design, not diagnosis, prediction, or rollback independently.

\subsection{Training and Execution Settings}
\label{sec:app:implementation_audit}

The documented training defaults use AdamW with learning rate $10^{-4}$, weight decay $0.01$, batch size 32, Huber transition $1.0$, and loss weights $1.0/0.3/0.1$ for regression, hard flags, and the residual auxiliary head. Training uses cosine learning-rate decay, at most 50 epochs, patience 5, and a 70/15/15 sample-ID split with seed 42. The auxiliary target is the stopped-gradient mean absolute prediction residual divided by ten and clamped to $[0,1]$.

The collection summary confirms five candidates per round. The retained code defaults specify predicted hard-pass threshold $0.5$, predicted-loss tolerance $0.3$, protection enrollment threshold $7.5$, and observed regression tolerance $0.5$; complete per-run overrides are not archived. For Eq.~\ref{eq:priority}, the planner takes dimension identifiers from the first three diagnosed problems and assigns $w_j(\mathcal{D}_t)=2.0$ to matching quality dimensions and $1.0$ otherwise. Diagnosis orders hard-requirement problems before descending severity. Hard identifiers can occupy these three slots but do not match a quality dimension; related-dimension lists do not receive the boost. These are binary target weights, not continuous severity weights. Surviving candidates are ranked by signed weighted gain, then by larger residual indicators. All-vetoed pools have priorities of negative infinity, so the residual ordering determines fallback. This is not reliability-based and has no established benefit; fallback and tie frequencies cannot be recovered because complete ranked candidate pools were not logged. Editor errors and rejected edits consume rounds, and another attempt requires a new candidate pool. Binary hard flags alone do not trigger observed rollback.

On Ads-100, rejection retains the previous image bytes and scores but does not restore prompt changes made before evaluation. Some subsequent before-paths reference a rejected output even though the editor receives retained bytes, as in round 7 of \texttt{ad\_cs\_020}. Retained-state analyses therefore follow acceptance flags rather than chaining paths. This mismatch also affects mixed-source training provenance: filtering rejected records does not repair a later accepted record's before-image path, so those paths require reconciliation with retained states before reuse. On public benchmarks, rewrite and regeneration proposals instead supply a one-call editing instruction; the original task instruction remains the evaluation context and is not overwritten. These descriptions concern the reported execution, not corrected reruns.

\paragraph{Configuration provenance.}
These defaults do not fully document every run. Archived V1 and V1.1 checkpoints have different trunk input widths (1088 versus 1111), and the retained inference code and usage examples select structural inputs. However, a complete launch record linking the reported trajectories to an exact checkpoint, training epoch, and hardware is unavailable; usage examples are not evidence of deployment. We therefore report V1.1 as an offline study without attributing its metrics to the online system. The cold-start split is recoverable and is specified in Appendix~\ref{sec:app:phi_ablation}. Online Ads-100 tasks overlap this data pool: 64 are in its training IDs, fifteen in validation, and thirteen in test. Without verified deployed training provenance, the full online cohort cannot establish unseen-task generalization. Online history carries the most recent accepted score delta; training uses the immediately preceding round when present after filtering, otherwise zeros. These definitions can diverge after rejection, and their frequency of divergence was not logged. Corrected state tracking, a verified checkpoint, and held-out-task reruns are needed before claiming that such implementation changes improve outcomes.

\section{Additional Experimental Results}
\label{sec:app:results}

\subsection{Seed-Quality Conditional Analysis}
\label{sec:app:seed_quality}

We split the 92 available LAMP trajectories at the exact median seed Avg15, $8.786666\ldots$. Ties join the upper group, producing 45/47 samples. For each sample, the seed is the first recorded before-score vector; the final vector is updated only after a non-reverted attempt. Rejected attempts leave the retained vector unchanged. We follow acceptance flags rather than chaining image paths because of the mismatch documented in Appendix~\ref{sec:app:implementation_audit}. Avg15 differences use the fifteen stored scores.

\begin{table}[!htbp]
\centering
\caption{\textbf{LAMP conditioned on seed quality.} Post-hoc groups; change is from each sample's own seed.}
\label{tab:seed-quality}
\footnotesize
\setlength{\tabcolsep}{4pt}
\begin{tabular}{@{}lrr@{}}
\toprule
 & Below median & At/above median \\
\midrule
Trajectories & 45 & 47 \\
Mean seed Avg15 & 8.492 & 8.935 \\
Mean change & $+0.197$ & $-0.110$ \\
95\% bootstrap CI & $[+0.102,+0.293]$ & $[-0.171,-0.050]$ \\
Improved / regressed / tied & 31 / 13 / 1 & 16 / 30 / 1 \\
Recorded attempts & 344 & 374 \\
Rejected attempts & 142 & 80 \\
\bottomrule
\end{tabular}
\end{table}

Intervals use 5000 within-group trajectory resamples, Python \texttt{random.Random(42)}, and linearly interpolated 2.5/97.5 percentiles. The weighted subgroup mean recovers the aggregate change $+0.040435$. This post-hoc split does not compare methods. Bounded scores, seed measurement noise, task difficulty, and missing LAMP trajectories can affect the association; neither causation nor generalization to the eight unavailable tasks is established.

\subsection{Extended Retained-State Diagnostics}
\label{sec:app:extended_logs}

These diagnostics use the same 92 LAMP trajectories and retained-state reconstruction as Appendix~\ref{sec:app:seed_quality}. For each dimension $j$, define $v_j=s_{\mathrm{final},j}-s_{\mathrm{seed},j}$ using exact stored decimal scores. A mixed vector has at least one strictly positive and one strictly negative entry; zero changes count as neither. There are 81 mixed vectors, five vectors dominating the seed, four dominated vectors, and two equal vectors, totaling 92. Among the 47 trajectories with positive Avg15 change, 42 have a loss in at least one dimension; among the 43 with negative Avg15 change, 39 have a gain. The equal-vector trajectories account for both Avg15 ties. These observations concern evaluator judgments and are not a human assessment of preservation.

For LAMP, CTA clarity improves in 73 samples and regresses in 15, with mean change $+1.551$. Layout following improves/regresses in 20/57 samples (mean $-0.372$), style following in 12/61 ($-0.310$), and scene following in 19/49 ($-0.208$); remaining samples tie in the respective dimension. The mean of the fifteen dimension-level means recovers the aggregate Avg15 change. No tolerance or significance threshold is used for these descriptive sign counts.

Action counts refer only to executed proposals, not all generated candidates. Prompt rewrites account for 478 attempts and 85 rejections; local edits for 214 and 134; regenerations for 26 and three. The totals recover 718 attempts and 222 rejections. Counting by trajectory yields 66 with at least one rejection. Attempt-count frequencies are: two rounds (one trajectory), four (one), five (one), six (one), seven (three), and eight (85). A rejected attempt consumes a round and does not update the retained score vector. Unequal defect difficulty, state quality, and policy selection prevent treating these route-specific rejection rates as causal comparisons.

\subsection{Cross-Benchmark Breakdowns}
\label{sec:app:cross_breakdowns}

\begin{table}[!htbp]
\centering
\caption{\textbf{Public image editing: complete results.} Up to four rounds per image. Results use method-specific completed sets; bold marks the higher metric value, not a paired-test result.}
\label{tab:cross-bench}
\small
\setlength{\tabcolsep}{5pt}
\renewcommand{\arraystretch}{1.16}
\begin{NiceTabular*}{\linewidth}{@{\extracolsep{\fill}}lrr@{}}
\CodeBefore
  \rowcolor{lamptableheader}{1}
  \rowcolor{lamptableshade}{2,7}
\Body
\toprule
\textbf{Metric} & \textbf{Loop} & \textbf{LAMP} \\
\midrule
\multicolumn{3}{@{}l}{\textit{GIE-Bench}} \\
Completed (of 50) & 44 & 39 \\
MCQ accuracy $\uparrow$ & 86.4\% & \textbf{92.3\%} \\
Non-edit CLIP similarity $\uparrow$ & \textbf{0.869} & 0.862 \\
Avg15 change $\uparrow$ & $+1.686$ & $\mathbf{+2.236}$ \\
\midrule
\multicolumn{3}{@{}l}{\textit{Complex-Edit (C2/C4/C6)}} \\
Completed (of 50) & 47 & 45 \\
Full-image CLIP similarity $\uparrow$ & \textbf{0.732} & 0.719 \\
Avg15 change $\uparrow$ & $\mathbf{+2.95}$ & $+2.94$ \\
\bottomrule
\end{NiceTabular*}
\end{table}

Table~\ref{tab:cross-bench} retains the complete metrics underlying Figure~\ref{fig:public-editing} in the main paper. Tables~\ref{tab:gie-breakdown} and~\ref{tab:ce-complexity} detail these aggregate results. GIE-Bench is grouped by edit type; Complex-Edit is grouped by the number of atomic edits. Counts are retained separately for each method, as the reported runs do not contain identical numbers of completed samples.

\begin{table}[!htbp]
\centering
\caption{\textbf{GIE-Bench per-edit-type results.} Opus 4.7 judges MCQ accuracy using a separate prompt without rubric scores. Entries show correct/completed counts and non-edit-region CLIP similarity; completed sets differ by method. LAMP attains 100\% accuracy in seven edit types and Loop in five.}
\label{tab:gie-breakdown}
\footnotesize
\setlength{\tabcolsep}{3pt}
\begin{tabular}{@{}lcccc@{}}
\toprule
                     & \multicolumn{2}{c}{Loop}       & \multicolumn{2}{c}{LAMP} \\
\cmidrule(lr){2-3}\cmidrule(lr){4-5}
Edit type            & MCQ & CLIP-sim                        & MCQ & CLIP-sim                        \\
\midrule
Add Object           & 5/5 & 0.913                           & 5/5 & \textbf{0.917} \\
Attribute Change     & 4/4 & \textbf{0.888}                  & 4/4 & 0.863          \\
Background Change    & 4/4 & 0.834                           & 4/4 & \textbf{0.856} \\
Color Change         & 4/5 & 0.885                           & \textbf{4/4} & \textbf{0.908} \\
Layout Modification  & 3/4 & \textbf{0.845}                  & 3/4 & 0.810          \\
Object Replacement   & 4/4 & 0.783                           & 3/3 & \textbf{0.834} \\
Remove Object        & 4/5 & \textbf{0.910}                  & 3/4 & 0.855          \\
Scene Change         & 4/5 & \textbf{0.919}                  & \textbf{5/5} & 0.857 \\
Size Change          & 2/4 & 0.822                           & 2/3 & \textbf{0.849} \\
Textual Edit         & 4/4 & \textbf{0.850}                  & 3/3 & 0.848          \\
\midrule
\textbf{Overall}     & \shortstack{\textbf{38/44}\\\textbf{86.4\%}} & 0.869 & \shortstack{\textbf{36/39}\\\textbf{92.3\%}} & 0.862 \\
\textbf{100\%-attained} & \textbf{5/10} & -- & \textbf{7/10} & -- \\
\bottomrule
\end{tabular}
\end{table}

\begin{table}[!htbp]
\centering
\caption{\textbf{Complex-Edit by instruction complexity.} Changes use each method's own seed and last retained image. Improved counts strictly positive Avg15 changes, not wins against the other method. Revert is rejected/recorded attempts, not rejected/API calls. Bold marks higher observed mean within each group; cohorts differ and no significance comparison is implied.}
\label{tab:ce-complexity}
\footnotesize
\setlength{\tabcolsep}{4pt}
\begin{tabular}{@{}lrccc@{}}
\toprule
Method & $N$ & $\Delta$Avg15 & Improved & Revert \\
\midrule
\multicolumn{5}{c}{\textbf{C2 (2 atomic edits)}} \\
\midrule
Loop & 15 & $+2.78$ & 15/15 & -- \\
LAMP & 15 & $\mathbf{+2.97}$ & 15/15 & \shortstack{18/60\\30.0\%} \\
\midrule
\multicolumn{5}{c}{\textbf{C4 (4 atomic edits)}} \\
\midrule
Loop & 17 & $\mathbf{+2.89}$ & 17/17 & -- \\
LAMP & 17 & $+2.76$ & 16/17 & \shortstack{15/68\\22.1\%} \\
\midrule
\multicolumn{5}{c}{\textbf{C6 (6 atomic edits)}} \\
\midrule
Loop & 15 & $\mathbf{+3.18}$ & 15/15 & -- \\
LAMP & 13 & $+3.13$ & 13/13 & \shortstack{10/52\\19.2\%} \\
\bottomrule
\end{tabular}
\end{table}

GIE-Bench reports perfect MCQ accuracy in seven LAMP categories and five Loop categories; each category has few completed samples. Across the 50 assigned tasks per method, Loop has 38 observed correct outputs and six unavailable outcomes, whereas LAMP has 36 and eleven. These correspond to observed-correct fractions of $76\%$ and $72\%$ of assigned tasks, respectively; unavailable outcomes are not imputed as incorrect. Completion-conditioned accuracy therefore does not establish a higher end-to-end success rate. Per-task reasons for unavailable outcomes are not recoverable from the result summaries. Complex-Edit mean gains are similar overall, but completion sets differ. For LAMP, Table~\ref{tab:ce-complexity} reconstructs 44 improved trajectories out of 45 and 43 rejected outputs among 180 recorded attempts ($23.9\%$), matching the collection summary. The subgroup counts are 18/60, 15/68, and 10/52. Every available trajectory has four recorded attempts; these denominators exclude any API errors that produced no record and do not count internal crop or global calls. Rejection rates describe selected actions and states, not an isolated causal protection benefit.

\subsection{Full Predictor Ablation}
\label{sec:app:phi_ablation}

Table~\ref{tab:ablation-phi} extends Figure~\ref{fig:predictor-ablation} with a zero-change baseline and the remaining common-test variants. The comparisons examine random heads, prompted reasoning, shared prediction features, SigLIP~\cite{zhai2023siglip}, action text, and structural augmentation. They characterize offline prediction, not online editing performance. The 797-record collection contains 100 task IDs; sorting IDs, shuffling with Python \texttt{random.Random(42)}, and assigning the first 70/next 15/last 15 IDs to train/validation/test recovers 558/119/120 records. The test IDs are \texttt{ad\_cs\_}\{005, 055, 076, 012, 070, 087, 014, 018, 029, 032, 036, 095, 004, 015, 082\}. Record order within each split does not affect these aggregate metrics; repeated-run and task-cluster intervals are not available.

\begin{table}[!htbp]
\centering
\caption{\textbf{Common-test action-effect prediction.} MAE and mean per-dimension Spearman use 120 records from 15 held-out task IDs in the 70/15/15 task-ID split of 797 records. Zero-change MAE is recomputed on this same test set; its Spearman is undefined because predictions are constant. Bold marks the best observed metric, not significance.}
\label{tab:ablation-phi}
\footnotesize
\setlength{\tabcolsep}{3pt}
\begin{tabular}{@{}p{0.65\linewidth}cc@{}}
\toprule
$\phi$ variant & MAE$\downarrow$ & $\rho_{\text{Sp}}\uparrow$ \\
\midrule
Zero-change ($\widehat\Delta=0$) & 0.342 & -- \\
\addlinespace[2pt]
V0 Untrained random head & 0.367 & 0.023 \\
\addlinespace[2pt]
V8 Opus 4.8 heuristic (prompted) & 0.422 & 0.099 \\
\addlinespace[2pt]
V3 Single-head per dim (no trunk) & 0.355 & 0.175 \\
\addlinespace[2pt]
V4 SigLIP encoder (ViT-B/16-SigLIP) & 0.349 & 0.152 \\
\addlinespace[2pt]
V5 Zero action-text (other inputs retained) & 0.342 & 0.269 \\
\addlinespace[2pt]
V6 No memory feature (= V1 basic) & 0.349 & 0.125 \\
\addlinespace[2pt]
\textbf{V1.1 Cold-start (+bbox+action+prev-$\Delta$)} & \textbf{0.339} & \textbf{0.271} \\
\bottomrule
\end{tabular}
\end{table}

The full structural configuration increases rank correlation from $0.125$ to $0.271$ relative to V6. This supports the combined features, not individual bounding-box, type, or previous-delta contributions.

\paragraph{Detailed comparisons.}
V1.1 has lower MAE and higher correlation than prompted V8. Against the same-test zero-change baseline, however, its unrounded MAE $0.339417$ versus $0.342111$ is only $0.8\%$ lower. Removing CTA clarity from the metric yields MAE $0.323269$ versus zero-change $0.323155$, eliminating this small average-error advantage. This metric exclusion is descriptive, not retraining or a causal feature ablation. V3 without a shared trunk reaches $\rho=0.175$; swapping CLIP for SigLIP gives $0.152$. V5 without action text reaches $0.269$, a difference of $0.002$ from V1.1. Image embeddings, scores, and structural inputs remain, so this does not show that structure alone carries all predictive information. V6 uses the archived basic V1 evaluation (MAE $0.3488$, rounded to $0.349$); historical planning-note numbers are not substituted for checkpoint metrics. Run-to-run variability and uncertainty intervals are unreported.

\paragraph{Mixed-source results use a different test set.}
V2 combines 2318 non-reverted records from Loop (797), LAMP (496), SLD (731), GIE-Loop (176), and GIE-LAMP (118). The same splitting procedure applied to its 144 task IDs gives 100/21/23 train/validation/test IDs and 1614/313/391 records. Its archived MAE $0.380$ and mean Spearman $0.208$ are measured on these 391 test records, not the common 120-record test. Moreover, 64 of the common-test records from eight task IDs belong to V2's training split. We therefore exclude V2 from Table~\ref{tab:ablation-phi}. On its own test set, zero-change MAE is $0.374646$, below V2's $0.380156$. Different sources, task splits, and sample counts preclude a controlled data-scaling comparison.

\subsection{Per-Dimension Predictor Diagnostics}
\label{sec:app:predictor_diagnostics}

Table~\ref{tab:evaluator-reliability} complements the predictor ablation with dimension-wise correlation, target magnitude, and signal frequency. These describe editing-effect prediction; evaluator repeatability and human agreement are assessed separately in \S\ref{sec:exp:reliability}.

On the 120-record test set, V1.1 has mean per-dimension Spearman $0.271$; 13 of 15 correlations round to at least $0.170$. Recomputing all $797\times15$ absolute score changes gives mean magnitude $0.291234$; the mean signal fraction with $|\Delta|\geq0.3$ rounds to $0.31$. These target magnitudes describe the full collection, not evaluator correctness. The test subset has a larger mean absolute change, $0.342111$, and supplies the same-test zero-change baseline in Table~\ref{tab:ablation-phi}; using the full-collection value instead would mix evaluation sets.

\begin{table}[!htbp]
\centering
\caption{\textbf{Per-dimension predictor diagnostics.} Correlation uses the reported 120-record evaluation; target magnitude and signal fraction ($|\Delta|\geq0.3$) use all 797 collected records. The overall target magnitude is recomputed over all fifteen dimensions and records; it is not the held-out zero-change baseline.}
\label{tab:evaluator-reliability}
\small
\begin{tabular}{lccc}
\toprule
Dimension                      & $\rho$ ($\phi$ test) & $\overline{|\Delta|}$ & Signal frac \\
\midrule
product\_preservation          & $+0.170$ & 0.298 & 0.38 \\
logo\_preservation             & $+0.333$ & 0.385 & 0.44 \\
person\_preservation           & $+0.000$ & 0.127 & 0.15 \\
text\_rendering                & $+0.278$ & 0.409 & 0.30 \\
style\_following               & $+0.275$ & 0.261 & 0.30 \\
scene\_following               & $+0.186$ & 0.275 & 0.33 \\
layout\_following              & $+0.338$ & 0.339 & 0.39 \\
aesthetics                     & $+0.301$ & 0.178 & 0.20 \\
image\_quality                 & $+0.259$ & 0.264 & 0.31 \\
realism                        & $+0.263$ & 0.372 & 0.40 \\
brand\_consistency             & $+0.302$ & 0.263 & 0.29 \\
cta\_clarity                   & $\mathbf{+0.411}$ & $\mathbf{0.572}$ & $\mathbf{0.43}$ \\
visual\_hierarchy              & $+0.369$ & 0.199 & 0.24 \\
color\_harmony                 & $+0.316$ & 0.198 & 0.20 \\
composition\_balance           & $+0.265$ & 0.230 & 0.26 \\
\midrule
\textbf{Overall}               & $\mathbf{+0.271}$ & \textbf{0.291} & \textbf{0.31} \\
\bottomrule
\end{tabular}
\end{table}

\subsection{API-Call and Cost Breakdown}
\label{sec:app:compute}

Table~\ref{tab:compute} retains nominal configuration accounting, not a measured per-trajectory invoice. LAMP's 66-call estimate assumes one editor and evaluator invocation per round, plus diagnosis and five proposals; the local editor can perform additional crop and global passes, and proposal-type selection introduces further overhead. Consequently these figures do not establish a matched-cost comparison. Relative to BoN with $K=8$, the listed counts differ by approximately $4.1\times$, whereas the listed fees differ by $1.56\times$. Local prediction incurs computation, not API fees.

\begin{table}[!htbp]
\centering
\caption{\textbf{Nominal API accounting, not measured totals.} Assumed per-call prices: image model \$0.040, evaluator \$0.015, diagnosis/proposal \$0.004. Iterative configurations allow eight rounds. Local computation and uncounted internal calls are excluded.}
\label{tab:compute}
\footnotesize
\setlength{\tabcolsep}{2pt}
\begin{tabular}{@{}p{0.32\linewidth}rrrrrr@{}}
\toprule
Method & Editor & Eval & Diag & Prop & \shortstack{Total\\API} & Cost \\
\midrule
B0 Single-shot            & 1  & 1  & 0  & 0  & 2  & \$0.055 \\
B1 BoN-random K=8         & 8  & 8  & 0  & 0  & 16 & \$0.440 \\
B1 BoN-random K=16        & 16 & 16 & 0  & 0  & 32 & \$0.880 \\
B3 SLD (adapted)          & 8  & 8  & 8  & 8  & 32 & \$0.504 \\
B6 Single-step edit       & 2  & 2  & 1  & 1  & 6  & \$0.118 \\
B7 Scalar reward loop     & 9  & 9  & 8  & 0  & 26 & \$0.527 \\
Loop               & 9  & 9  & 8  & 8  & 34 & \$0.559 \\
\textbf{LAMP $N{=}5$} & 9  & 9  & 8  & 40 & \textbf{66} & \textbf{\$0.687} \\
\bottomrule
\end{tabular}
\end{table}

\subsection{Dimension-Level Human Agreement}
\label{sec:app:human_alignment}

Table~\ref{tab:human-dimensions} expands Figure~\ref{fig:evaluator-alignment}. Four annotators rate the same 48-image assignment block; correlations use per-dimension human medians. The final membership is verified against the assignment and annotations: 24 Ads-100, sixteen Complex-Edit, and eight GIE-Bench images, drawn as one block from the 200-image annotation pool rather than a newly balanced 48-image sample. The retained sampling script uses seed 42, but the exact launch and later assignment changes are not documented. The interface omits method labels and evaluator scores; sample IDs remain available through the API, and all four annotators see the same image order. This is not evidence of a fully documented blinded protocol.

For binary reanalysis, a pass requires at least three of four votes. The sole 2--2 tie is for logo integrity and is counted as non-pass; this reproduces the archived $95.8\%$ agreement. Counting that tie as pass would yield $97.9\%$, so the convention matters. No other constraint has a tie. The historical policy is not documented, and this explicit recomputation does not establish a pre-specified tie rule. Pairwise human Spearman ranges from $0.16$ to $0.30$. Evaluator and human-median Avg15 standard deviations are $0.84$ and $0.87$, with mean offset $+0.68$. Trajectory differences cancel constant offsets, not biases that vary with the editing action.

The separate 91-image, five-repeat study has mean ICC $0.928$, median $0.931$, and range $[0.876,0.984]$. Unanimous agreement is $100\%$ for logo integrity and brand compliance and $98.9\%$ for text legality and product identity (overall $99.5\%$). High agreement alone does not establish sensitivity to rare violations. Negative human correlations are retained rather than omitted.

\begin{table}[t]
\centering
\caption{\textbf{Human--evaluator correlations.} Same 48-image subset; rows follow Spearman order.}
\label{tab:human-dimensions}
\small
\setlength{\tabcolsep}{5pt}
\renewcommand{\arraystretch}{1.12}
\begin{NiceTabular*}{\linewidth}{@{\extracolsep{\fill}}lr@{}}
\CodeBefore
  \rowcolor{lamptableheader}{1}
  \rowcolor{lamptableshade}{3,5,7,9,11,13,15}
\Body
\toprule
\textbf{Dimension} & \textbf{Spearman} $\rho$ \\
\midrule
Logo preservation & $+0.64$ \\
Brand consistency & $+0.56$ \\
Realism & $+0.50$ \\
Image quality & $+0.45$ \\
Color harmony & $+0.37$ \\
Style following & $+0.37$ \\
Product preservation & $+0.37$ \\
Text rendering & $+0.26$ \\
Scene following & $+0.24$ \\
Layout following & $+0.21$ \\
Aesthetics & $+0.20$ \\
Visual hierarchy & $+0.17$ \\
Composition balance & $-0.03$ \\
CTA clarity & $-0.21$ \\
Person preservation & $-0.48$ \\
\midrule
Mean across dimensions & $+0.24$ \\
\bottomrule
\end{NiceTabular*}
\end{table}

\subsection{Retained-State Evaluation and Statistical Comparisons}
\label{sec:app:provisional_statistics}

\begingroup
\setlength{\intextsep}{6pt}
\titlespacing*{\paragraph}{0pt}{1.5ex plus 0.2ex}{1em}
The available cohorts contain 92 LAMP, 100 Loop, 93 SLD, 98 scalar-loop, and 100 single-step trajectories. Final state is the last accepted output, or the initial image if every recorded attempt is rejected. Included records contain all fifteen score fields and four hard flags; no missing task is imputed. The 92-task LAMP denominator reflects task IDs with emitted trajectory records: eight assigned tasks have no records, rather than incomplete score vectors. The collector summary reports 100 successful returns because the wrapper can treat an empty record list as a successful function return; it does not establish 100 evaluable trajectories. The eight per-task causes cannot be recovered without exception logs. Editing changes use each run's own seed, consistent with Table~\ref{tab:main-ads}. BoN final quality uses the selected candidate's fifteen scores; no same-ID seed change is reported for unconditioned resampling.

\paragraph{Seed and final quality.}
Different runs do not share a common seed mean: LAMP starts at $8.718$, Loop at $8.748$, SLD at $8.673$, scalar loop at $8.730$, and single-step at $8.761$. Final Avg15 is $8.76$ for LAMP, $8.24$ for SLD, and $8.13$ for the scalar loop. Final hard-pass counts are 91/92, 81/93, 77/98, 94/100, and 94/100 for LAMP, SLD, scalar loop, Loop, and single-step, respectively. These statistics use the same retained-state definition as the main results.

\paragraph{Joint outcomes and replay.}
Using exact stored decimal scores with no tolerance, LAMP has five jointly dominating and four jointly dominated final vectors out of 92. Equal vectors count in neither category. LAMP retains improvements on 47 images, regressions on 43, and ties on two, with 222 rejections across 718 attempts. Endpoint replay replaces the retained final score with the final attempted score, yielding mean change $-0.180362$ rather than $+0.040435$, a difference of $0.220797$. Subsequent actions remain unchanged, so this comparison is not an online no-rollback experiment.

\paragraph{Archived change comparisons.}
Table~\ref{tab:provisional-pvalues} reports archived Wilcoxon signed-rank tests of change values against LAMP on intersecting task IDs: 92 pairs for single-shot, both BoN variants, single-step, and Loop; 85 for SLD; and 90 for the scalar loop. Editing methods use each run's own seed, but initial images can differ, so task-ID pairing is not matched-seed control. Single-shot uses a zero-change vector by definition: its row tests LAMP's change against zero rather than comparing two independent editing strategies. BoN uses selected final Avg15 minus a fixed seed-average reference of $8.748$, not a task-specific seed. These mixed-reference tests are not final-score comparisons and do not establish matched-seed editing gains. The displayed $p$-values are unadjusted for the seven comparisons.

\begin{table}[!htb]
\centering
\caption{\textbf{Archived change comparisons.} Unadjusted Wilcoxon $p$-values against LAMP on intersecting task IDs. Editing changes use own seeds; single-shot uses zero; BoN subtracts fixed reference $8.748$. These are not final-score or matched-seed tests.}
\label{tab:provisional-pvalues}
\small
\setlength{\tabcolsep}{5pt}
\renewcommand{\arraystretch}{1.12}
\begin{NiceTabular*}{\linewidth}{@{\extracolsep{\fill}}lr@{}}
\CodeBefore
  \rowcolor{lamptableheader}{1}
\Body
\toprule
\textbf{Method} & \textbf{Change-test} $p$ \\
\midrule
Single-shot & $0.47$ \\
BoN, $K=8$ & $5\times10^{-4}$ \\
BoN, $K=16$ & $8\times10^{-5}$ \\
SLD (adapted) & $2\times10^{-9}$ \\
Single-step edit & $0.56$ \\
Scalar-reward loop & $8\times10^{-13}$ \\
Loop & $0.004$ \\
\bottomrule
\end{NiceTabular*}
\end{table}

\paragraph{Improvement and rejection rates.}
Table~\ref{tab:provisional-rates} summarizes Ads-100 LAMP outcomes using the main definitions. Improvement is a positive retained seed-to-final Avg15 change, counted over trajectories; rejection is counted over attempted edits. Unassigned cohort rates are excluded.

\begin{table}[!htb]
\centering
\caption{\textbf{LAMP improvement and rejection on Ads-100.} Improvement uses 92 trajectories; rejection uses 718 recorded attempts. These rates describe different events and denominators.}
\label{tab:provisional-rates}
\small
\setlength{\tabcolsep}{5pt}
\renewcommand{\arraystretch}{1.12}
\begin{NiceTabular*}{\linewidth}{@{\extracolsep{\fill}}lrr@{}}
\CodeBefore
  \rowcolor{lamptableheader}{1}
\Body
\toprule
\textbf{Outcome} & \textbf{Count} & \textbf{Rate} \\
\midrule
Improved trajectories & 47/92 & 51.1\% \\
Rejected attempts & 222/718 & 30.9\% \\
\bottomrule
\end{NiceTabular*}
\end{table}
\par
\endgroup

\clearpage
\let\lamptwocolumn\twocolumn
\renewcommand{\twocolumn}[1][]{\par\noindent\begingroup\setlength{\textwidth}{\dimexpr\textwidth-2pt\relax}#1\endgroup\par}
\captionsetup{hypcap=false}
\twocolumn[{
\begin{minipage}{\textwidth}
\section{Editing Trajectories and Pilot Analysis}
\label{sec:app:trajectories}

\subsection{Selected LAMP Trajectories}
\label{sec:app:planning_trajectories}

Figure~\ref{fig:trajectory} reconstructs retained Avg15 after each attempt from acceptance flags in the original LAMP log. Rejected-output scores are plotted separately; they are not substituted into the retained trajectory. Main-paper Figure~\ref{fig:failure} shows actual seed and last-retained images for two of these samples. These are selected examples rather than a representative sample of failures.

\par\medskip
{\centering
\includegraphics[width=\linewidth]{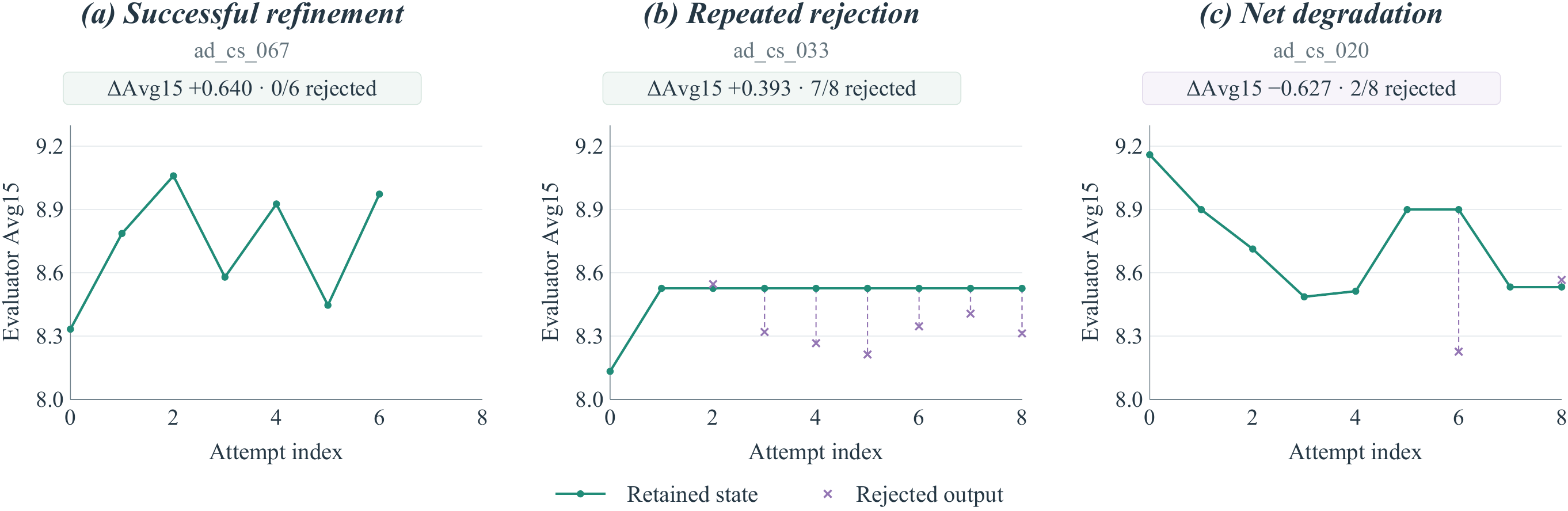}\par}
\captionof{figure}{\textbf{Retained states versus rejected outputs.} Lines follow accepted state changes; crosses mark rejected attempted scores. Retained scores remain flat at rejection, but may decrease after acceptance. The three trajectories reject 0/6, 7/8, and 2/8 logged attempts, respectively. Monotonicity is not guaranteed.}
\label{fig:trajectory}
\par\medskip
\end{minipage}
}]

\subsection{Severity-First Iteration}
\label{sec:app:pilot}

\paragraph{Illustrative pilot observations.}
A separate ten-prompt, four-round Loop pilot reports a luxury-watch example changing from Avg15 $8.98$ to $8.48$ while CTA clarity improves and brand consistency, layout, and aesthetics decline. Four of ten final images score below their seeds, and nine repeat an action-type/problem-dimension pair. These observations do not identify the cause of each loss or show that the learned predictor would have prevented it. They are not pooled with the larger runs.

\paragraph{Multi-dimensional trade-off statistics (pilot).}
The 40 pilot records report mean Avg15 change $+0.03$, CTA-clarity change $+0.27$ (standard deviation $1.05$), and mean layout, composition, and brand-consistency changes of $-0.10$, $-0.05$, and $-0.04$. These describe co-occurring changes, not a causal effect of optimizing CTA. The full Loop run separately reports mean losses of $0.23$ in composition, $0.32$ in layout, $0.21$ in aesthetics, $0.29$ in style, and $0.30$ in scene following. A distinct twenty-prompt, four-round LAMP pilot contains 80 recorded attempts and thirteen rejections. Its dimension-wise seed-to-last-retained regression rates use twenty trajectories: 55\% for aesthetics and composition and 50\% for style. These pilot statistics follow acceptance flags and are not pooled with the main retained-state results. Different cohorts and round limits preclude estimating a controlled reduction from these pilot/full-run contrasts.

\let\twocolumn\lamptwocolumn

\end{document}